\documentclass{article}
\usepackage[T1]{fontenc}

\makeatletter\@namedef{ver@algorithmic.sty}{}\makeatother
\usepackage[preprint]{icml2027}
\icmltitlerunning{Selecting Weight Decay Parameters in a Single Pass}
\usepackage{amsmath,amssymb,amsthm,booktabs,graphicx,tikz,float,xcolor}

\usepackage[pageanchor=false,colorlinks=true,linkcolor=blue,citecolor=blue,urlcolor=blue]{hyperref}

\usepackage{natbib}
\usepackage{array}
\usepackage{algorithm}
\usepackage[noend]{algpseudocode}
\algrenewcommand{\algorithmiccomment}[1]{\hfill// #1}
\usepackage{caption}
\usepackage{enumitem}
\usepackage{placeins}
\usepackage[normalem]{ulem}
\setlist[itemize]{leftmargin=1em}
\setlist[enumerate]{leftmargin=1.5em}
\graphicspath{{Figures/main/}{Figures/appendix/}}
\newtheorem{theorem}{Theorem}\newtheorem{assumption}{Assumption}\newtheorem{proposition}{Proposition}
\newtheorem{lemma}{Lemma}
\newtheorem{remark}{Remark}
\DeclareMathOperator*{\argmin}{arg\,min}

\newcommand{\R}{\mathbb{R}}
\newcommand{\cL}{\mathcal{L}}
\newcommand{\cR}{\mathcal{R}}
\newcommand{\cX}{\mathcal{X}}

\newcommand{\norm}[1]{\left\Vert #1 \right\Vert}
\newcommand{\algname}{MoAD}

\newcommand{\etalevelset}{E_{\eta}}
\newcommand{\subpanel}[3]{\begin{minipage}[t]{0.245\linewidth}\centering{\scriptsize #2}\\[1pt]\includegraphics[width=\linewidth]{#1}\\[-1pt]{\scriptsize #3}\end{minipage}}

\AtBeginDocument{\let\cite\citep}

\begin{document}
\twocolumn[
\icmltitle{Selecting Weight Decay Parameters in a Single Pass}
\begin{icmlauthorlist}
\icmlauthor{Camille Castera}{inst}
\icmlauthor{Yann Traonmilin}{inst}
\icmlauthor{Jean-François Aujol}{inst}
\end{icmlauthorlist}
\icmlaffiliation{inst}{Univ. Bordeaux, CNRS, Bordeaux INP, IMB, UMR 5251, F-33400 Talence, France}
\icmlcorrespondingauthor{Camille Castera}{camille.castera@math.u-bordeaux.fr}
\vskip 0.3in
]
\printAffiliationsAndNotice{}
\begin{abstract}
We propose an algorithm that selects the parameter of Tikhonov regularization, or weight decay, in a single pass of gradient descent, instead of solving the regularized problem for many values.
Taking inspiration from Morozov's discrepancy principle, we fix a threshold on the sub-optimality of the loss and look for the largest regularization parameter that satisfies it, alternately updating the model and the regularization parameters. We prove linear convergence to the optimal parameter for least squares, and show empirically that the method extends to general losses and mini-batch approximations.
In machine learning, it efficiently matches a costly grid-searched weight decay and accelerates grokking without tuning.
\end{abstract}

\section{Introduction}\label{sec:intro}

\label{sec:intro-problem}
 Training machine learning (ML) models and solving inverse problems typically amount to solving
\begin{equation}\label{eq:tikhonov}
  \theta^\star_\lambda \;=\; \argmin_{\theta\in\R^d}\; \cL(\theta)+\lambda\,\cR(\theta),
\end{equation}
where the solution $\theta^\star_\lambda \in \R^d$ is an estimation of the parameter of interest, $\cL$ is called the loss function or data-fidelity term, and $\cR$ is a regularization term enforcing prior knowledge on the  solution. The estimation $\theta^\star_\lambda$ depends on $\lambda \geq 0$, a scalar parameter setting a trade-off between $\cL$ and $\cR$ whose choice is crucial in practice: if set too small regularization is almost ineffective, set too large the data-fidelity term becomes negligible. In practice $\lambda$ is often found by sweeping a large grid of values and solving \eqref{eq:tikhonov} for each candidate. Alternative approaches for hyper-parameter selection such as Bayesian optimization
\cite{snoek2012practical} typically require solving \eqref{eq:tikhonov} many times, and bilevel formulations with hypergradients \cite{bengio2000gradient, lorraine2020optimizing} optimize a validation loss using inverse Hessian-vector products. Sweeping values on a grid becomes more problematic in problems where the grokking phenomenon arises \cite{power2022grokking}: that is, problems where the generalization benefit brought by the regularizer $\cR$ appears only very late (after many iterations of an optimization algorithm, \citealt{liu2023omnigrok}), requiring long optimization runs to select $\lambda$.
\begin{figure}[!b]\centering
\includegraphics[width=\linewidth]{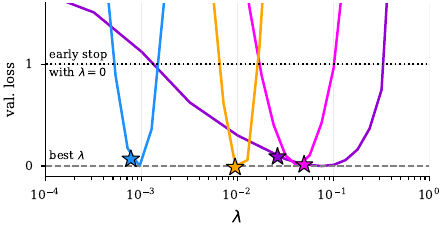}\\
\includegraphics[width=\linewidth]{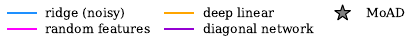}
\caption{In a single pass, our method (\algname) finds a weight-decay parameter $\lambda$ that improves generalization comparably to the best $\lambda$. Curves: validation loss against $\lambda$, rescaled so that 1 is early stopping and 0 the best $\lambda$, stars: \algname, see Section~\ref{sec:earlystopping}.}
\label{fig:headroom}
\end{figure}

This work focuses on $\cR(\theta) = \Vert R\theta\Vert^2$, where $R\in\R^{d\times d}$ is an invertible matrix. The case $R=I_d$, known as Tikhonov regularization in inverse problems, is used to favor low-norm solutions. It also corresponds to the popular weight decay in deep learning, where it is believed to favor generalization in neural networks \cite{krogh1991simple}, provided $\lambda$ is well-chosen, which is difficult in general. 

In this work, we propose a criterion (and an algorithm) for the selection of the regularization parameter $\lambda$: given a desired sub-optimality threshold $\eta> 0$ on $\cL(\theta)$, we ask for the largest regularization parameter $\lambda$ with $\cL(\theta)$ staying below this threshold. In the regularized minimization framework of~\eqref{eq:tikhonov}, this can be naturally formulated as finding
\begin{equation}\label{eq:max-lambda}
\lambda^\star(\eta) \;=\; \max_{\lambda \geq 0} \;\lambda  \quad\text{subject to}\quad \cL(\theta^\star_\lambda)-\cL^\star\le\eta,
\end{equation}
where $\cL^\star$ is the minimum value of $\cL$. Problem~\eqref{eq:max-lambda} selects the largest $\lambda$ such that $\cL(\theta^\star_\lambda)$ is $\eta$-close to the minimum of $\cL$. 
Under suitable convexity and non-degeneracy assumptions, problem  \eqref{eq:max-lambda}  is equivalent  (Section~\ref{sec:notation})  to the constrained minimization problem \eqref{eq:constrained}.
\begin{equation}\label{eq:constrained}
	\min_{\theta}\; \cR(\theta) \quad\text{subject to}\quad \cL(\theta)-\cL^\star\le\eta.
\end{equation}
While at first glance it seems that this formulation has no additional interest since $\eta$ has to be carefully chosen,  this parameter is a threshold on the value of the loss, and can thus often be set from the problem itself (see Section~\ref{sec:eta}). In particular \eqref{eq:constrained} is known in the inverse-problems literature as the constrained formulation of Morozov's principle \cite{morozov1966solution} where $\eta$ is set based on the level of noise the data contains. In learning, we will show that $\eta$ can be chosen in various ways, notably based on training accuracy in classification, or when validation loss increases to prevent over-fitting (see Section~\ref{sec:eta}).

Problem~\eqref{eq:constrained} is not new and is used for least-squares inverse problems \cite{engl1996regularization}, where $\cL(\theta) = \norm{\cX(\theta)-y}^2$, with $\cX\colon \R^d\to \R^m$ and $y\in\R^m$. 
When $\cX$ is linear (represented by a matrix $X\in\R^{m\times d}$), the optimal $\lambda^\star(\eta)$ can be found by SVD, intractable at large scale, or hybrid Krylov methods \cite{chung2024survey, cornelis2020projected} that update $\lambda$ on the fly within Krylov subspaces of linear least squares, requiring storing their basis. For non-linear $\cX$, $\lambda^\star(\eta)$ can be similarly found by solving a sequence of linearized problems, each with an inner Krylov-based method \cite{cornelis2021sequential}.  These methods do not scale well or are not easily transferable beyond least squares.

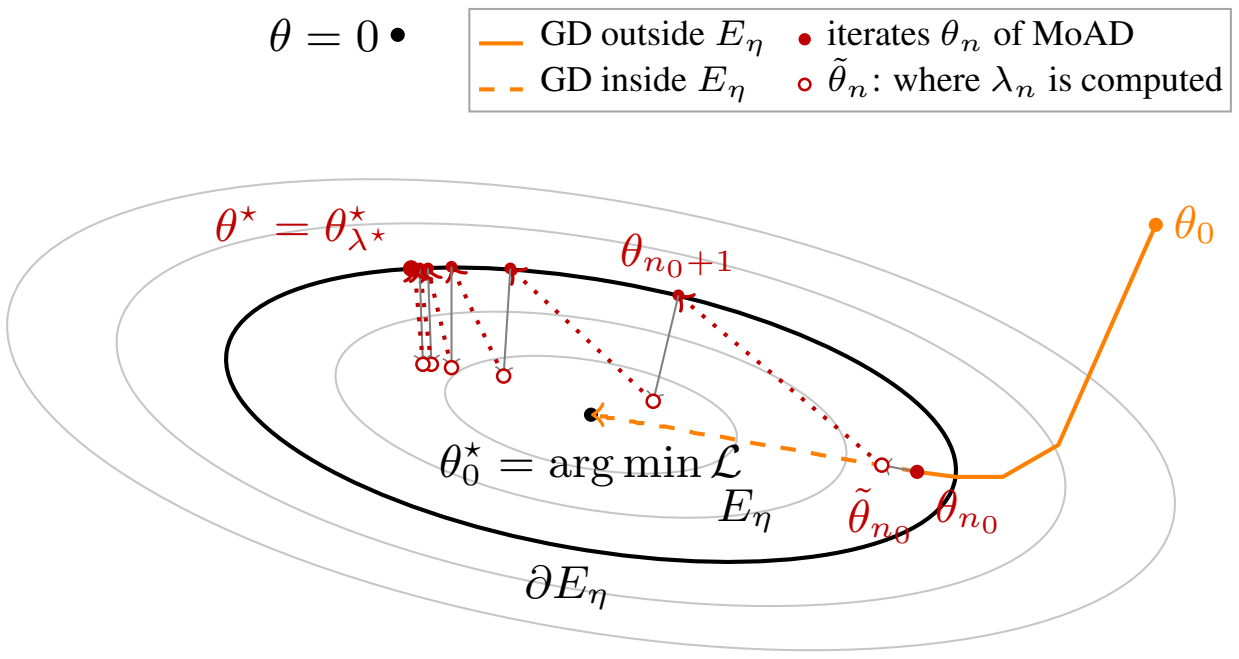
\begin{figure}[t]\centering
\resizebox{\linewidth}{!}{\begin{tikzpicture}[scale=1.15, every node/.style={font=\small}]
  \foreach \s in {0.4, 0.7, 1.3, 1.6}
    \draw[gray!45, rotate around={-10:(3.28,-2.00)}] (3.28,-2.00) ellipse ({2.2*\s} and {0.8*\s});
  \draw[thick, rotate around={-10:(3.28,-2.00)}] (3.28,-2.00) ellipse (2.2 and 0.8);
  \node[below] at (3.14,-2.79) {$\partial \etalevelset$};
  \node at (4.20,-2.57) {$\etalevelset$};
  \fill (2.13,0.26) circle (1.2pt) node[left] {$\theta=0$};
  \fill (3.28,-2.00) circle (1.2pt) node[below, yshift=-2pt] {$\theta_0^\star=\arg\min\cL$};
  \draw[thick, orange] (6.64,-0.87) -- (6.06,-2.18) -- (5.73,-2.37) -- (5.45,-2.37) -- (5.22,-2.34);
  \draw[thick, orange, dashed, ->] (5.22,-2.34) -- (5.01,-2.30) -- (4.82,-2.27) -- (4.65,-2.24) -- (4.50,-2.21) -- (4.37,-2.19) -- (4.25,-2.17) -- (4.15,-2.15) -- (4.05,-2.13) -- (3.97,-2.12) -- (3.90,-2.11) -- (3.83,-2.09) -- (3.77,-2.08) -- (3.72,-2.07) -- (3.67,-2.07) -- (3.63,-2.06) -- (3.59,-2.05) -- (3.56,-2.05) -- (3.53,-2.04) -- (3.50,-2.04) -- (3.48,-2.03) -- (3.45,-2.03) -- (3.44,-2.03) -- (3.42,-2.02) -- (3.40,-2.02) -- (3.39,-2.02) -- (3.38,-2.02) -- (3.37,-2.01) -- (3.36,-2.01) -- (3.35,-2.01) -- (3.34,-2.01) -- (3.34,-2.01) -- (3.33,-2.01) -- (3.33,-2.01) -- (3.32,-2.01) -- (3.32,-2.00) -- (3.31,-2.00) -- (3.31,-2.00) -- (3.31,-2.00) -- (3.30,-2.00) -- (3.28,-2.00);
  \fill[orange] (6.64,-0.87) circle (1.2pt) node[right] {$\theta_0$};
  \draw[->, gray, thin] (5.22,-2.34) -- (5.01,-2.30);
  \draw[->, dotted, thick, red!75!black] (5.01,-2.30) -- (3.80,-1.29);
  \fill[white, draw=red!75!black, line width=0.5pt] (5.01,-2.30) circle (1.1pt);
  \fill[red!75!black] (3.80,-1.29) circle (1.0pt);
  \draw[->, gray, thin] (3.80,-1.29) -- (3.65,-1.92);
  \draw[->, dotted, thick, red!75!black] (3.65,-1.92) -- (2.80,-1.13);
  \fill[white, draw=red!75!black, line width=0.5pt] (3.65,-1.92) circle (1.1pt);
  \fill[red!75!black] (2.80,-1.13) circle (1.0pt);
  \draw[->, gray, thin] (2.80,-1.13) -- (2.76,-1.77);
  \draw[->, dotted, thick, red!75!black] (2.76,-1.77) -- (2.45,-1.12);
  \fill[white, draw=red!75!black, line width=0.5pt] (2.76,-1.77) circle (1.1pt);
  \fill[red!75!black] (2.45,-1.12) circle (1.0pt);
  \draw[->, gray, thin] (2.45,-1.12) -- (2.45,-1.72);
  \draw[->, dotted, thick, red!75!black] (2.45,-1.72) -- (2.31,-1.13);
  \fill[white, draw=red!75!black, line width=0.5pt] (2.45,-1.72) circle (1.1pt);
  \fill[red!75!black] (2.31,-1.13) circle (1.0pt);
  \draw[->, gray, thin] (2.31,-1.13) -- (2.33,-1.70);
  \draw[->, dotted, thick, red!75!black] (2.33,-1.70) -- (2.26,-1.13);
  \fill[white, draw=red!75!black, line width=0.5pt] (2.33,-1.70) circle (1.1pt);
  \fill[red!75!black] (2.26,-1.13) circle (1.0pt);
  \draw[->, gray, thin] (2.26,-1.13) -- (2.28,-1.70);
  \draw[->, dotted, thick, red!75!black] (2.28,-1.70) -- (2.23,-1.13);
  \fill[white, draw=red!75!black, line width=0.5pt] (2.28,-1.70) circle (1.1pt);
  \fill[red!75!black] (2.23,-1.13) circle (1.0pt);
  \fill[red!75!black] (5.22,-2.34) circle (1.2pt) node[below right] {$\theta_{n_0}$};
  \node[red!75!black, below, yshift=-1pt] at (5.01,-2.30) {$\tilde\theta_{n_0}$};
  \node[red!75!black, above] at (3.80,-1.29) {$\theta_{n_0+1}$};
  \fill[red!75!black] (2.21,-1.13) circle (1.4pt) node[above left] {$\theta^\star=\theta^\star_{\lambda^\star}$};
  \node[draw=gray!70, anchor=north west, font=\scriptsize, inner sep=1.5pt] at (2.55,0.42) {%
    \begin{tabular}{@{}c@{\hspace{3pt}}l@{\hspace{6pt}}c@{\hspace{3pt}}l@{}}
      \tikz\draw[thick, orange] (0,0) -- (0.3,0); & GD outside $\etalevelset$ &
      \tikz\fill[red!75!black] (0,0) circle (1.2pt); & iterates $\theta_n$ of \algname{}\\
      \tikz\draw[thick, orange, dashed] (0,0) -- (0.3,0); & GD inside $\etalevelset$ &
      \tikz\filldraw[fill=white, draw=red!75!black, line width=0.5pt] (0,0) circle (1.1pt); & $\tilde\theta_n$: where $\lambda_n$ is computed
    \end{tabular}};
\end{tikzpicture}}
\caption{Behavior of Algorithm~\ref{alg:method} before and after entering the sublevel set. Gradient descent enters $\etalevelset$ at $\theta_{n_0}$ and converges to the unregularized minimizer (dashed) while \algname{} alternates between gradient steps $-\mu\nabla\cL(\theta_n)$ (grey lines) and update of $\lambda_n$ while moving in direction $-\mu\nabla\cR(\theta_n)$.\label{fig:geometry}}
\end{figure}

\paragraph{Our method and contributions}\label{sec:contributions} 
We propose Morozov Alternating Descent (\algname{}), an algorithm for solving~\eqref{eq:max-lambda} beyond least squares.
We run gradient descent (GD) with $\lambda=0$ until $\cL(\theta)-\cL^\star\le\eta$. Then, each step selects $\lambda_n$ as the largest value that keeps the gradient update of~\eqref{eq:tikhonov} in the sublevel set $\etalevelset= \{\theta : \cL(\theta)-\cL^\star\le\eta\}$. We show $\lambda_n$ has a closed form in the quadratic case, and can be approximated efficiently with a safeguard otherwise. The steps maintain a cost $O(d)$, and the whole process is a single pass with no inner solving of \eqref{eq:tikhonov} (see Algorithm~\ref{alg:method}, Figure~\ref{fig:geometry}).
\begin{itemize}[leftmargin=*, itemsep=1pt, topsep=2pt]
	\item
	For linear least squares with weight decay, we show the iterates reach the boundary $\partial \etalevelset$ after finitely many steps and stay on it while $\lambda_n$ and $\theta_n$ converge linearly to $\lambda^\star(\eta)$ and to the solution of \eqref{eq:constrained}, respectively (Theorem~\ref{thm:main}). 
	\item
	\algname{} works for general twice-differentiable functions (Section~\ref{sec:nonquadratic}), and we propose a mini-batch variant (Section~\ref{sec:minibatch}). On a range of inverse and machine learning problems, our method gets close to the optimal $\lambda^\star(\eta)$.
	\item
	In machine learning, we show that $\eta$ can be set by a validation criterion, that \algname{} matches a grid-searched $\lambda$ without tuning (Figure~\ref{fig:headroom}) and accelerates grokking.
\end{itemize}

\begin{algorithm}[t]
\caption{Morozov Alternating Descent (MoAD)}\label{alg:method}
\begin{algorithmic}[1]
\Require $\theta_0\in\R^d$, step size $\mu>0$, sub-optimality $\eta>0$
\For{$n=0,1,2,\dots$}
  \State $\tilde\theta_n \gets \theta_n-\mu\nabla\cL(\theta_n)$
  \State $d_n\gets-\mu\nabla\cR(\theta_n)$
  \If{$\cL(\theta_n)-\cL^\star>\eta$}
    \State $\lambda_n \gets 0$
  \Else
    \State $a_n\gets\frac12\langle d_n,\nabla^2\cL(\tilde\theta_n)\,d_n\rangle$
    \State $b_n\gets\langle\nabla\cL(\tilde\theta_n),d_n\rangle$
    \State $c_n\gets\eta-\bigl(\cL(\tilde\theta_n)-\cL^\star\bigr)$
    \State $\lambda_n\gets\lambda_{\mathrm{root}}=\dfrac{-b_n+\sqrt{b_n^2+4a_nc_n}}{2a_n}$\label{line:root}
    \If{$\cL(\tilde\theta_n+\lambda_n d_n)-\cL^\star>\eta$} \Comment{safeguard}
      \State $\lambda_n\gets\textsc{Interpolation}(\lambda_{\mathrm{root}})$ \Comment{Sec.~\ref{sec:nonquadratic}}
    \EndIf
  \EndIf
  \State $\theta_{n+1} \gets \tilde\theta_n+\lambda_n d_n$
\EndFor
\end{algorithmic}
\end{algorithm}

\section{Related Work}\label{sec:related}

Rules to choose the Tikhonov parameter \cite{tikhonov1963solution} include the discrepancy principle \cite{morozov1966solution}, cross-validation \cite{golub1979gcv} and the L-curve \cite{hansen1992lcurve} (see \citealt{engl1996regularization}). Morozov's principle is usually solved by root finding on $\lambda$ \cite{reinsch1967smoothing}, or using the constrained formulation \cite{vandenberg2008probing}, each evaluation requiring a (possibly inexact) solution of a regularized problem. Other methods update a regularization parameter along the iterations, for linear \cite{gazzola2014automatic} or nonlinear \cite{hanke1997regularizing} least squares. 
Landweber iterations \cite{landweber1951iteration, engl1996regularization} use the threshold $\eta$ to stop GD rather than to select $\lambda$ (Section~\ref{sec:quadratic-exp}). 
In machine learning, Morozov's principle was used for SVMs \cite{oneto2016tikhonov} and for early stopping in kernel methods \cite{celisse2021analyzing}.

Problem \eqref{eq:max-lambda} is bilevel with lower level \eqref{eq:tikhonov}, but is degenerate: it boils down to the single-level problem \eqref{eq:constrained}, of which $\lambda^\star$ is the Lagrange multiplier.
Hypergradient methods \cite{pedregosa2016hyperparameter} and single-loop bilevel algorithms \cite{luketina2016scalable, dagreou2022framework} optimize the upper-level objective by differentiating through the lower-level solution. Here there is no objective in $\lambda$, only a feasibility condition, and $\lambda_n$ is chosen so that the next iterate lies on $\partial\etalevelset$.
Problem \eqref{eq:constrained} with $\eta\to 0$ is studied in simple bilevel optimization \cite{beck2014first, zhang2024functionally}, where $\lambda^\star(\eta)$ is not computed.

Instead of penalizing the norm, one can constrain it during training \cite{srivastava2014dropout, franke2024cpr}, but this bound has no a priori meaning (unlike $\eta$). 
Constraints on the loss are usually handled by dual ascent on a multiplier \cite{platt1987constrained, chamon2020pac}, which needs its own step size and satisfies the constraint only at convergence or on average.
Closest to our work, dynamic barrier gradient descent (DBGD, \citealt{gong2021automatic}) tackles \eqref{eq:constrained} in a single loop with $\theta_{n+1}=\theta_n-\mu\big(\nabla\cR(\theta_n)+\nu_n\nabla\cL(\theta_n)\big)$, where $\nu_n\ge0$ is given in closed form by a first-order condition driving $\cL(\theta_n)$ below $\cL^\star+\eta$.
It was also used to select weight decay, with $\eta=0$ only. Our updates instead rely on a second-order model and track $\partial\etalevelset$, and we prove convergence for least squares, while the guarantees of DBGD hold in continuous time \cite{gong2021automatic} or, for a variant, only with $\eta=0$ \cite{cao2025complexity}. 
Stochastic versions of DBGD \cite{ahmadi2026stochastic, cortild2026stochastic} only treat $\eta=0$.

\section{Theoretical and Practical Settings}\label{sec:setting}

\subsection{Notation, Assumptions and Equivalent Formulations}\label{sec:notation}
For a twice-differentiable loss $\cL\colon\R^d\to\R$ with minimum $\cL^\star$ and a regularizer $\cR(\theta) =\|R\theta\|^2$ where $R \in\R^{d\times d}$ is an invertible linear operator, we define $\cL^\lambda := \cL+\lambda\cR$. Following~\eqref{eq:tikhonov}, $\theta^\star_\lambda = \arg \min_{\theta}  \cL^\lambda(\theta)$ and $\theta^\star_0$ is the minimizer of the  unregularized loss $\cL$. We denote $\lambda^\star:=\lambda^\star(\eta) $ the solution of \eqref{eq:max-lambda} and $\theta^\star:=\theta^\star_{\lambda^\star}$. The boundary of $\etalevelset$ is $\partial \etalevelset:=\{\theta : \cL(\theta)-\cL^\star=\eta\}$ and, as in Algorithm~\ref{alg:method}, $\tilde{\theta}_n = \theta_n - \mu \nabla \cL(\theta_n)$ and $d_n = - \mu \nabla \cR (\theta_n)$.

For linear least squares, $\cL(\theta)=\|X\theta-y\|^2$, we denote by $s$ and $S$ the smallest and largest non-zero eigenvalues of
$X^\top X$.
Two assumptions will be used in our theoretical results.  
\begin{assumption}[non-triviality]\label{ass:problem}
  We assume $\cL(0)-\cL^\star>\eta$, i.e.\ $0\notin \etalevelset$.
\end{assumption}
\begin{assumption}\label{ass:identityReg}
  $R^\top R=I_d$, i.e.\ $\cR(\theta)=\|\theta\|^2$.
\end{assumption}
Assumption~\ref{ass:problem}  ensures that $\lambda^\star = \infty$ is not an admissible solution (see Appendix~\ref{sec:comment_ass} for details).  Assumption~\ref{ass:identityReg} is used for Theorem~\ref{thm:main} but can be relaxed at the cost of an additional hypothesis on $\eta$ (see the discussion and extensions of Theorem~\ref{thm:main} in Section~\ref{sec:quadratic} and Appendix~\ref{sec::invertible_R}).

In this theoretical setting we have the equivalence between the two problems~\eqref{eq:max-lambda} and \eqref{eq:constrained}. 
\begin{proposition}\label{prop:equivalence}
  Let $\cL(\theta)=\|X\theta-y\|^2$ with $X^\top X$ of full rank. Suppose Assumptions~\ref{ass:problem} and~\ref{ass:identityReg} hold. Then
  $f(\lambda)=\cL(\theta^\star_\lambda)-\cL^\star$ is continuous and strictly increasing on $[0,+\infty)$, with $f(0)=0$ and
  $\lim_{\lambda\to\infty}f(\lambda)=\cL(0)-\cL^\star$. Hence there is a unique $\lambda^\star>0$ with $f(\lambda^\star)=\eta$, the feasible set of
  \eqref{eq:max-lambda} is $[0,\lambda^\star]$, and $\theta^\star=\theta^\star_{\lambda^\star}\in\partial \etalevelset$ is the unique solution of
  \eqref{eq:constrained}, with $\nabla\cL(\theta^\star)=-\lambda^\star\nabla\cR(\theta^\star)$.
\end{proposition}
The proof is provided in Section~\ref{sec:proof_equivalence}. This equivalence is provided to put our proposed formulation in the  context of convex  programming. In practice the equivalence may not hold without convexity and \eqref{eq:constrained} does not say how to find $\lambda^\star$.

\subsection{Choosing $\eta$ in Practice}\label{sec:eta}
By setting $\eta$ instead of $\lambda$, we replace the choice of $\lambda$, which balances $\cL$ and $\cR$, whose behaviors are generally unknown, by a criterion only on $\cL$. We provide simple selection rules for $\eta$. 

\begin{itemize}
	\item \textbf{Noisy data} For linear regression $\cL(\theta) = \norm{X\theta - y}^2$ with data $y\in\R^m$ corrupted by noise with (known) variance $\sigma^2\geq 0$, Morozov's principle prescribes to fix the sub-optimality threshold $\eta = O(\sigma^2 m)$. 

	\item \textbf{Validation-based decision} 
Many learning tasks use a validation criterion (based on independent data) and check that it improves along the training iterations.
We thus propose the natural way of setting the threshold $\cL^\star +\eta$: take $\cL(\theta_n)$ at the iteration $n$ that did best on the validation criterion. The validation set is used only once, to set $\eta$, and $\lambda$ is set only using the training loss. 
 This is similar to early stopping, except we can further minimize $\cR$ while staying at the sub-optimality level.

	\item \textbf{Grokking-based strategy} In classification, minimizing $\cL$ past $100$\% \emph{training} accuracy can suddenly improve validation accuracy. This phenomenon, called grokking \cite{power2022grokking}, is slowed down by a small weight-decay parameter $\lambda$ \cite{liu2023omnigrok}, and tuning $\lambda$ is hard since it occurs late. We run GD with $\lambda=0$ until $100\%$ training accuracy is reached at iteration $n$ (this does not mean $\cL(\theta_n)=\cL^\star$), set $\eta$ such that $\cL^\star+\eta= \cL(\theta_n)$, and then run \algname{}. We show below that this mostly removes the need to tune $\lambda$.
\end{itemize}

\begin{figure*}[t]\centering
\subpanel{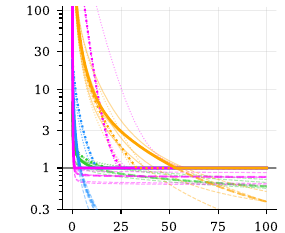}{$(\cL(\theta_n)-\cL^\star)/\eta$}{iteration (\% of $N$)}\hfill\subpanel{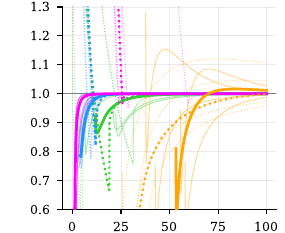}{$\lambda_n/\lambda^\star$}{iteration (\% of $N$)}\hfill\subpanel{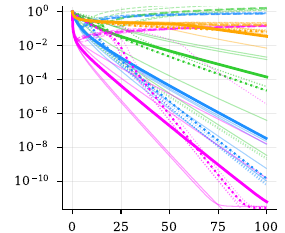}{$\|\theta_n-\theta^\star_{\lambda^\star}\|/\|\theta_0-\theta^\star_{\lambda^\star}\|$}{iteration (\% of $N$)}\hfill\subpanel{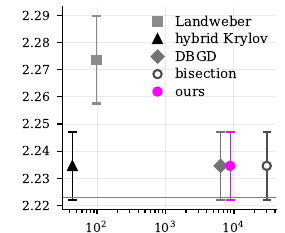}{deconvolution: error vs.\ cost}{number of oracle calls}\\[4pt]
\includegraphics[scale=0.8]{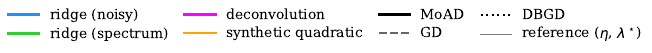}
\caption{Results on quadratic problems (one color per problem). Thin lines represent five different seeds and bold lines are the trajectory of the median run (the third to enter $\etalevelset$). Iterations are shown as a percentage of the total number of iterations $N$.
Before entering $\etalevelset$, GD and \algname{} coincide. Dotted: DBGD \cite{gong2021automatic}. Right: reconstruction error $\|\theta-\theta_{\mathrm{true}}\|$ against the number of oracle calls on deconvolution, comparison with bisection, Landweber iterations (GD stopped by Morozov's principle), hybrid Krylov and DBGD. 
}
\label{fig:quadratics}
\end{figure*}
\subsection{Experimental Protocol}\label{sec:protocol}
Each of Sections~\ref{sec:quadratic} to~\ref{sec:minibatch} studies its algorithm both theoretically and empirically. We use experiments to illustrate convergence on quadratic losses (Section~\ref{sec:quadratic}), and to evaluate the extensions of \algname{} to non-quadratic functions (Section~\ref{sec:nonquadratic}) and mini-batches (Section~\ref{sec:minibatch}). 
We use a common set of inverse problems and learning tasks, with quadratic and non-quadratic losses, described in Appendix~\ref{app:problems}. The threshold $\eta$ follows Section~\ref{sec:eta}. The step size $\mu$ is tuned on a grid for GD and reused by \algname{}. \algname{} is compared with GD ($\lambda=0$, i.e.\ early stopping), DBGD and the reference $\theta^\star_{\lambda^\star}$. Costs of the methods are counted in oracle calls (Appendix~\ref{app:reproducibility}) and compared at the same accuracy.

\begin{figure*}[t]\centering
\subpanel{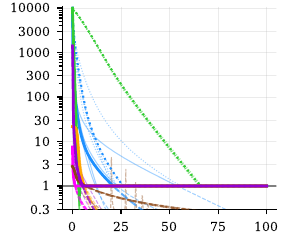}{$(\cL(\theta_n)-\cL^\star)/\eta$}{iteration (\% of $N$)}\hfill\subpanel{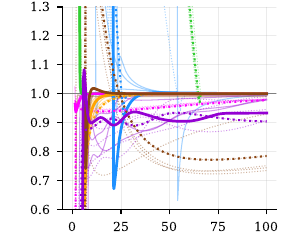}{$\lambda_n/\lambda^\star$}{iteration (\% of $N$)}\hfill\subpanel{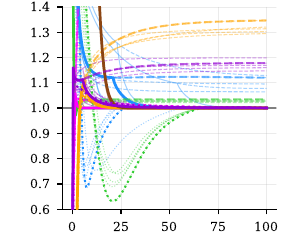}{$\|\theta_n\|/\|\theta^\star_{\lambda^\star}\|$}{iteration (\% of $N$)}\hfill\subpanel{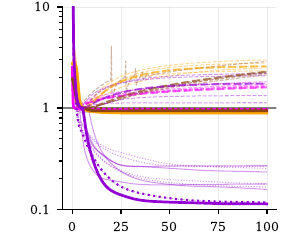}{validation / best early stop}{iteration (\% of $N$)}\\[4pt]
\includegraphics[scale=0.8]{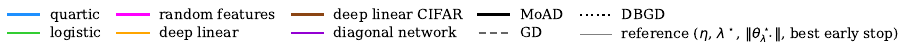}
\caption{Performance on non-quadratic problems (one color per problem). Lines have the same meaning as in Figure~\ref{fig:quadratics}. For these problems we show the norm rather than the distance to $\theta^\star_{\lambda^\star}$, which is not unique for factorized models.}
\label{fig:nonquadratic}
\end{figure*}
\section{Quadratic Losses}\label{sec:quadratic}
In this section, we show linear convergence for strongly convex quadratics and validate the result experimentally.

\subsection{Main Theorem}

Once the iterates of \algname{} enter the sublevel set $\etalevelset$, the algorithm performs iterative gradient updates using the gradient of the regularized loss with a specific, iteration-dependent, choice of $\lambda_n$ for $\lambda$. Indeed, $ \theta_{n+1} = \theta_n - \mu \nabla \cL^{\lambda_n}(\theta_n) = \tilde{\theta}_n+ \lambda_n d_n $  where $\lambda_n$ is chosen as the largest $\lambda$ such that $\theta_ {n+1} \in \etalevelset$.  More precisely, define
\begin{equation}\label{eq:gn}
	g_n(\lambda)= \cL(\tilde{\theta}_n+\lambda d_n)- \cL^\star - \eta
\end{equation}
When $\cL$ is quadratic, $\lambda_n$ is the largest  root of the polynomial $g_n(\lambda)$. In order to further generalize the selection of $\lambda_n$, we identify $g_n(\lambda)$ with its second-order Taylor expansion at $\lambda =0$. The quadratic equation in $\lambda$ is thus:
\begin{multline}\label{eq:model}
	\lambda^2\underbrace{\frac12\langle d_n,\nabla^2\cL(\tilde\theta_n)\,d_n\rangle}_{a_n}
	+ \lambda \underbrace{\langle\nabla\cL(\tilde\theta_n),d_n\rangle}_{b_n}
	\\
	-\underbrace{(\eta-\bigl(\cL(\tilde\theta_n)-\cL^\star\bigr))}_{c_n} 
	= 0.
\end{multline}
and $\lambda_n $ is chosen as its largest root (their expressions for least squares are in Section~\ref{sec:notation_annex}). The same rule will be used for non-quadratic functions with the safeguard in Algorithm~\ref{alg:method}. 
The largest root is well defined when $a_n>0$, \textit{i.e.} when $\cL$ is strictly convex along $d_n$.\footnote{Else we set $\lambda_n=0$ which can only happen for non-convex $\cL$ or a singular Hessian, it did not occur in our experiments.} When $\cL$ is quadratic, the Taylor expansion is \emph{exact} (and equals $g_n$), so $\theta_{n+1}\in \partial \etalevelset$ and the safeguard rule of Algorithm~\ref{alg:method}  is never used. We have the following convergence result.
\begin{theorem}\label{thm:main}
  Let $\cL(\theta)=\|X\theta-y\|^2$ with $X^\top X$ of full rank and let Assumptions~\ref{ass:problem} and~\ref{ass:identityReg} hold. Run
  Algorithm~\ref{alg:method} with
  \[
    0<\mu\le\mu_{\max}:=\min\Bigl\{\frac{1}{4S},\ \frac{\sqrt P-\sqrt\eta}{4S\sqrt\eta}\Bigr\},
  \]
  where $P:=\cL(0)-\cL^\star$. Then the iterates enter $\etalevelset$ at finite time $n_0$, $\theta_n\in\partial \etalevelset$ for every $n\ge n_0+1$, and with 
$q:=1-\mu s\in(0,1)$,
  \[
    \begin{aligned}
    \|\theta_n - \theta^\star\|&\le q^{(n-n_0-1)/2}\sqrt{\cR(\theta_{n_0+1})-\cR(\theta^\star)}, \\
    |\lambda_n-\lambda^\star|&\le C_\mu\, q^{(n-n_0-1)/2}\sqrt{\cR(\theta_{n_0+1})-\cR(\theta^\star)}, 
    \end{aligned}
  \]
  for a constant $C_\mu$ depending on $\mu$, $s$, $S$, $\lambda^\star$, $P$, $\eta$. In particular $\theta_n\to\theta^\star$ and
  $\lambda_n\to\lambda^\star$ linearly after entering $\partial\etalevelset$.
\end{theorem}

The proof is deferred to Appendix~\ref{sec:proof_main_thm}, where an explicit bound on $n_0$ is given using the classical convergence of gradient descent for strongly convex functions. 
The constant $C_\mu$ also has an explicit expression given therein. The proof of convergence of the  algorithm is not straightforward as it relies heavily on the geometry of $\cL$ and $\cR$. Remark that the rate $q$ does not depend on $\lambda^\star$.
We provide two extensions in Appendices~\ref{sec:rank_deficient} and~\ref{sec::invertible_R} for  rank-deficient $X^\top X$ (with a more technical proof involving contraction in the kernel of $X^\top X$), and for arbitrary invertible $R$, where global convergence requires an additional constraint on $\eta$ (depending on the conditioning of $X$ and $R$). 
We leave open the question of relaxing this constraint but  our experiments suggest it might not be needed.

\subsection{Experiments on Quadratic Functions}\label{sec:quadratic-exp}
\label{sec:inverse}
\label{sec:deblurring}

We ran \algname{} on quadratic problems with $\eta$ set by the noise level for the inverse problems (deconvolution and deblurring), by the validation turn for ridge regression (Section~\ref{sec:eta}), and to $10^{-4}(\cL(\theta_0)-\cL^\star)$ on a synthetic problem, where there is no natural choice for $\eta$. Efficient solvers exist for linear least squares (Section~\ref{sec:related}). Our goal here is thus mainly to validate Theorem~\ref{thm:main}.

As predicted by Theorem~\ref{thm:main}, the iterates enter $\etalevelset$ and stay on $\partial\etalevelset$ while $\lambda_n$ converges to $\lambda^\star$ (Figure~\ref{fig:quadratics}, left).
\algname{} also works beyond $R=I_d$ (Figure~\ref{fig:general} in Appendix~\ref{app:deblurring}). On the deblurring of a $256\times256$ image, $\lambda_n$ converges to $\lambda^\star$ with Sobolev and finite-difference penalties (covered by the extension of Theorem~\ref{thm:main} in Appendix~\ref{sec::invertible_R}), and for total variation, which is outside the scope of our results.

On deconvolution, \algname{} reaches the same solution and error as a bisection on $\lambda$, with about three times fewer calls (Figure~\ref{fig:quadratics}, right). DBGD has a comparable cost, but only after tuning its step size, while \algname{} uses the same step size as GD. 
The hybrid Krylov method~\cite{kilmer2001choosing,chung2024survey} performs very well. It is the right method for linear least squares. Our approach will prove more useful for non-quadratic losses and stochastic cases where hybrid Krylov does not apply.

\section{Beyond Quadratic Functions}\label{sec:nonquadratic} 

\subsection{The Second-Order Model}
The main interest of our approach is that it can be extended beyond quadratic $\cL$. As before, once the iterates are inside the sublevel set $\etalevelset$, at iteration $n$ and point $\tilde{\theta}_n$, we want to select the $\lambda\geq 0$ such that $g_n(\lambda)=0$ (defined in \eqref{eq:gn}). 
When $\cL$ is convex but not quadratic  the second-order Taylor expansion \eqref{eq:model} is not exact anymore and its root $\lambda_{\mathrm{root}}$ (line~\ref{line:root} of Algorithm~\ref{alg:method}) is not exactly the largest feasible $\lambda$.
This is where we use a safeguard to ensure that $\theta_{n+1}$ stays inside $\etalevelset$. This corresponds to $\textsc{Interpolation}(\lambda_{\mathrm{root}})$ in the algorithm, which is fully specified in Appendix~\ref{app:algorithms}. 

In short, if $\lambda_{\mathrm{root}}$ yields an iterate in the constraint, \textit{i.e.}, $\tilde{\theta}_n + \lambda_{\mathrm{root}} d_n \in \etalevelset$, we set  $\lambda_n=\lambda_{\mathrm{root}}$ and $\theta_{n+1}$ accordingly.	
Otherwise, since $g_n(0)\leq 0$, by convexity of $\lambda \mapsto \cL(\tilde{\theta}_n + \lambda d_n)$ the root of $g_n$ lies in $[0,\lambda_{\mathrm{root}})$.
	Finding it is a $1$-dimensional problem in which $g_n(0)=-c_n$, $g_n'(0)=b_n$ and $g_n(\lambda_{\mathrm{root}})$ are already known. By Taylor's formula with integral remainder,
	\begin{equation*}
		g_n(\lambda)=-c_n+b_n\lambda+\lambda^2\int_0^1(1-s)\,g_n''(s\lambda)\,\mathrm{d}s.
	\end{equation*}
	Note that \eqref{eq:model} replaces the integral by its value at $\lambda=0$, \textit{i.e.}, $a_n = \frac{1}{2} g_n''(0)$. Taken at $\lambda=\lambda_{\mathrm{root}}$, the formula gives
	\begin{equation*}
	 \int_0^1(1-s)\,g_n''(s\lambda_{\mathrm{root}})\,\mathrm{d}s=a_n+\frac{g_n(\lambda_{\mathrm{root}})}{\lambda_{\mathrm{root}}^2} \stackrel{\mathrm{def}}{=} \tilde{a}_n. 
	\end{equation*}
	We try the largest root of \eqref{eq:model} with $a_n$ replaced by $\tilde a_n$, which must lie in $[0,\lambda_{\mathrm{root}})$ since $\tilde a_n>a_n$. This is the quadratic that matches $g_n$ at $0$ (value and slope) and at $\lambda_{\mathrm{root}}$, so its root is exact when $g_n''$ is constant on $[0,\lambda_{\mathrm{root}}]$ and gives a good guess otherwise.
	If needed, we finish with a few secant steps (the full process is in Appendix~\ref{app:algorithms}). In our experiments it needs two to three times fewer evaluations of $\cL$ than a bisection (Table~\ref{tab:ablation} in Appendix~\ref{app:algorithms}).
	Interestingly, if $\cL$ is non-convex, the search still returns a feasible $\lambda$, but possibly not the largest.

\paragraph{Additional cost}
Our approach is more expensive than a classical gradient step as it requires a Hessian-times-vector product (plus a few evaluations of $\cL$ for the interpolation). Yet we stress that it does not require constructing the full Hessian matrix and has computational and memory costs proportional to that of a gradient, \textit{i.e.} $O(d)$ \cite{pearlmutter1994fast}.
In the quadratic case, a direct Morozov solver factorizes $X^\top X + \lambda R^\top R$ for each value $\lambda$ tried, which has a memory cost of $O(d^2)$. With additional structure on the problem it is sometimes possible to reduce this cost (as Krylov methods do for least squares), but \algname{} keeps an $O(d)$ cost without special-structure assumptions and extends beyond quadratic functions.

\begin{remark}
	One could replace \eqref{eq:model} and the interpolation by a bisection or a line search at $\tilde{\theta}_n$ in the direction $-\mu \nabla\cR(\theta_n)$. 
	We empirically show (Table~\ref{tab:ablation} in the Appendix) that our approach, while expensive at first glance, actually finds $\lambda$ faster, making it worth the cost in practice. 
\end{remark}

\subsection{Experiments on Non-Quadratic Functions}\label{sec:nonquadratic-exp}

We set $\eta$ as in Section~\ref{sec:quadratic-exp}.
We consider six problems, three convex ones and three non-convex ``factorized'' models, that is, where $\theta=(U,V)$ is made of two parameters interacting as a product $UV$ or $U\odot V$. 
Factorized models are used as a simple setting to study the behavior of weight decay in neural networks. For these models, weight decay on $U$ and $V$ induces a convex penalty on their product (notably an $\ell_1$ penalty for the diagonal network $U\odot V$, \citealt{hoff2017lasso}). Thus, $\lambda^\star$ can still be computed exactly.

Beyond quadratic functions, we observe the same behavior on all problems: the iterates enter and stay inside  $\etalevelset$, and $\lambda_n$ gets close to the optimal $\lambda^\star$ (Figure~\ref{fig:nonquadratic}), even on non-convex problems. This is thanks to the truncated Taylor expansion and the interpolation that make \algname{} work for non-quadratic cases. They are crucial to keep the iterates inside $\etalevelset$. DBGD reaches $\lambda^\star$ on the quartic and logistic losses and the deep linear network (cheaper than \algname{} on the quartic loss, about ten times more costly on logistic regression), but stays further from $\lambda^\star$ than our method on random features, deep linear CIFAR and diagonal network, with a slightly higher validation loss on average.

\begin{figure*}[t]\centering
\subpanel{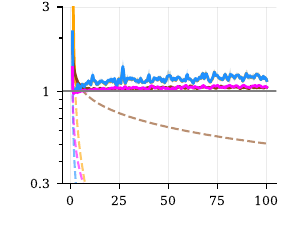}{$(\cL(\theta_n)-\cL^\star)/\eta$}{iteration (\% of $N$)}\hfill\subpanel{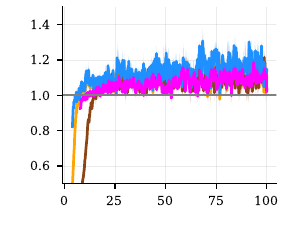}{effective $\lambda$ per step $/\lambda^\star$}{iteration (\% of $N$)}\hfill\subpanel{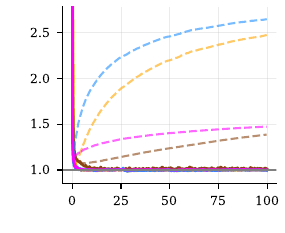}{validation / full batch}{iteration (\% of $N$)}\hfill\subpanel{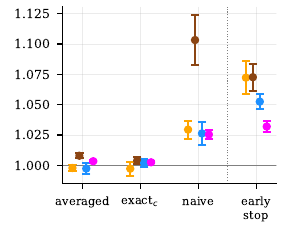}{final validation / full batch}{}\\[4pt]
\includegraphics[scale=0.8]{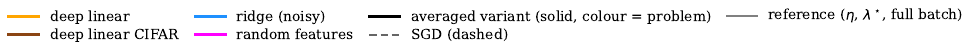}
\caption{Behavior of Algorithm~\ref{alg:minibatch} when using mini-batch approximation compared to SGD. Right: comparison (w.r.t. the full-batch version) between the algorithm and heuristic variants showing that $c_n$ must be correctly approximated.	}
\label{fig:minibatch}
\end{figure*}
\section{Mini-Batch Adaptations}\label{sec:minibatch}

\begin{algorithm}[t]
	\caption{MoAD with mini-batches (averaged variant)}\label{alg:minibatch}
	\begin{algorithmic}[1]
		\Require $\theta_0\in\R^d$, step size $\mu>0$, sub-optimality $\eta>0$, period $T\in\mathbb{N}$
		\For{$n=0,1,2,\dots$}
		\State $\mu_n\gets\mu/\sqrt{n+1}$; draw $B_n$
		\State $\tilde\theta_n\gets\theta_n-\mu_n\nabla\cL_{B_n}(\theta_n)$
		\If{$(n+1)\bmod T\neq0$}
		\State $\theta_{n+1}\gets\tilde\theta_n$
		\Else
		\State draw $\tilde B_n$; \ $d_n\gets-\mu_n\nabla\cR(\theta_n)$
		\State $\hat a_n,\hat b_n$ as in \eqref{eq:model} with $\cL_{\tilde B_n}$
		\State $\hat c_n\gets\eta-\bigl(\frac1T\sum_{j=n-T+1}^{n}\cL_{B_j}(\theta_j)-\cL^\star\bigr)$
		\If{$\hat c_n\ge0$}
		\State $\lambda_n\gets\dfrac{-\hat b_n+\sqrt{\hat b_n^2+4\hat a_n\hat c_n}}{2\hat a_n}$
		\Else
		\State $\lambda_n\gets0$
		\EndIf
		\State $\theta_{n+1}\gets\tilde\theta_n+\lambda_n d_n$
		\EndIf
		\EndFor
	\end{algorithmic}
\end{algorithm} 

\subsection{The Stochastic Variants}
When $\cL$ is a large finite sum, we propose a stochastic adaptation of \algname{} relying on mini-batch approximations:
\begin{equation}\label{eq:finitesum}
	\begin{gathered}
	\cL(\theta) = \frac{1}{I} \sum_{i=1}^{I} \cL_i(\theta) \quad \text{approximated by} \\
	\cL_{B}(\theta) = \frac{1}{\vert B\vert} \sum_{i\in B} \cL_i(\theta),
	\end{gathered}
\end{equation}
where $I\in \mathbb{N}$ and $B\subset \{1,\ldots, I\}$. In that setting, we propose Algorithm~\ref{alg:minibatch} where at each iteration $n$, a mini-batch $B_n$ is drawn independently and uniformly at random and is used to perform the update $\tilde\theta_n=\theta_n-\mu_n\nabla\cL_{B_n}(\theta_n)$, with $\mu_n = \mu/\sqrt{n+1}$, and $\nabla \cL_{B_n}$ as in \eqref{eq:finitesum}.
Every $T\in\mathbb{N}$ iterations, another mini-batch $\tilde{B}_n$ is drawn independently of $B_n$. It is used to compute the coefficients of $\hat a_n\lambda^2+\hat b_n\lambda-\hat c_n=0$, where $\hat a_n$, $\hat b_n$ are defined as in \eqref{eq:model} but with $\nabla\cL$ and $\nabla^2\cL$ replaced by the derivatives of $\cL_{\tilde B_n}$.
The coefficient $\hat{c}_n$ is computed using an average over the last $T$ iterations: $\hat{c}_n = \eta - (\frac{1}{T} \sum_{j=n-T+1}^{n} \cL_{B_j}(\theta_j)-\cL^\star)$ and $\lambda_n$ is the largest root of the resulting polynomial.

The additional mini-batch $\tilde{B}_n$ is used so that $\hat{a}_n$ and $\hat{b}_n$ are unbiased estimators: denoting by $\mathcal{F}_n$ the mini-batches drawn up to iteration $n-1$ (so that $\theta_n$ is fixed given $\mathcal F_n$),
\begin{equation}\label{eq:unbiased}
	\begin{aligned}
	&\mathbb E\bigl[\nabla\cL_{B_n}(\theta_n)\,\big|\,\mathcal F_n\bigr]=\nabla\cL(\theta_n), \\
	&\mathbb E\bigl[\hat a_n-a_n\,\big|\,\mathcal F_n\bigr]=\mathbb E\bigl[\hat b_n-b_n\,\big|\,\mathcal F_n\bigr]=0
	\end{aligned}
\end{equation}
This holds because $\tilde B_n$ is independent of $B_n$, hence of $\tilde\theta_n$, and would not hold if we used $B_n$ again. Using $\tilde{B}_n$ comes at no additional cost since the coefficients are still computed only once. Note that the resulting $\lambda_n$ is \emph{not unbiased} since it is the largest root of a second-order polynomial, so it is a non-linear function of $\hat{a}_n$, $\hat{b}_n$, $\hat{c}_n$. 

Algorithm~\ref{alg:minibatch} does not update $\lambda_n$ at every iteration because it averages the loss over $T>0$ iterations before computing $\hat{c}_n$. We do so because (at first order),
\[
\begin{aligned}
	c_n &= {\eta-\bigl(\cL(\tilde{\theta}_n)-\cL^\star\bigr)} \\
	&\simeq {\eta-\bigl(\cL(\theta_n)-\cL^\star\bigr)} + \mu_n \langle \nabla\cL(\theta_n),\nabla\cL_{B_n}(\theta_n)\rangle,
\end{aligned}
\]
so eventually as $\theta_n$ gets close to $\partial \etalevelset$, $\eta - (\cL(\theta_n)-\cL^\star)\simeq 0$ and $c_n= O(\mu_n)$, meaning that as $\mu_n$ decays, $c_n$ must be approximated with \emph{higher accuracy}, while the error of a mini-batch estimate of $c_n$ does not decay with $\mu_n$, as it only depends on the batch size. 
Approximating $c_n$ correctly is even more important given that the sign of $\hat c_n$ decides whether $\lambda_n>0$. Indeed $c_n$  acts as a switch mechanism that detects whether $\tilde\theta_n$ is inside $\etalevelset$ so $\lambda_n$ is positive only when $\hat c_n\geq 0$. Averaging $\cL_{B}$ over $T$ iterations yields no extra cost and empirically significantly tames the error on $c_n$ and stabilizes the algorithm.
Note that \emph{we do not use the interpolation step} (Section~\ref{sec:nonquadratic}) since it requires evaluating the full loss.

\subsection{Experiments with Mini-Batch Approximations}\label{sec:minibatch-exp}
In this setting, the hybrid Krylov methods no longer apply, and we compare against SGD, run with the same step sizes and mini-batches. For reference only, we run GD stopped at the validation turn (the early stop of Figure~\ref{fig:minibatch}, right).
  
  In the right of Figure~\ref{fig:minibatch} we first show that a non-averaged (naive) mini-batch adaptation of \algname{} fails and that a non-practical (because expensive) variant, called $\mathrm{exact_c}$ where $c_n$ is computed in full-batch (while approximating $a_n$ and $b_n$ on mini-batches) performs much better than the naive approach. This shows that $c_n$ is the key coefficient to approximate. Algorithm~\ref{alg:minibatch}, which averages the coefficient $\hat{c}_n$ over $T$ consecutive mini-batches, performs similarly to the one with exact $c_n$ but at a much cheaper cost (no full-batch pass), achieving the best of both worlds. Since $\lambda_n$ is updated only every $T$ iterations it is $\lambda_n/T$ that gets close to the optimal value $\lambda^\star$ (Figure~\ref{fig:minibatch}, second plot), yet it settles slightly above $\lambda^\star$ and is right on average but does not converge. The loss is also slightly above $\cL^\star+\eta$, because $c_n$ is still estimated. This does not seem to degrade validation as Algorithm~\ref{alg:minibatch} improves validation over early stopping without having any parameter $\lambda$ to tune. 

\begin{figure*}[t]\centering
\begin{minipage}[t]{0.32\linewidth}\centering{\scriptsize Modular addition, quadratic}\\[2pt]\includegraphics[height=2.9cm,width=\linewidth,keepaspectratio]{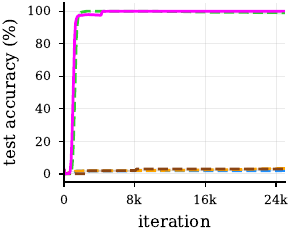}\end{minipage}\hfill
\begin{minipage}[t]{0.32\linewidth}\centering{\scriptsize Modular addition, ReLU}\\[2pt]\includegraphics[height=2.9cm,width=\linewidth,keepaspectratio]{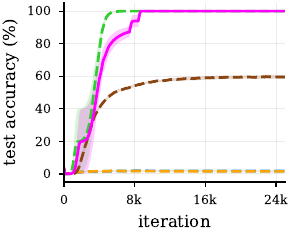}\end{minipage}\hfill
\begin{minipage}[t]{0.32\linewidth}\centering{\scriptsize MNIST (Omnigrok)}\\[2pt]\includegraphics[height=2.9cm,width=\linewidth,keepaspectratio]{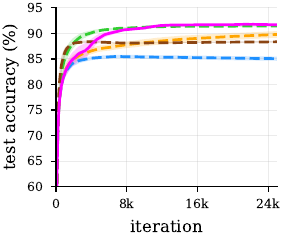}\end{minipage}\\
\includegraphics[scale=0.8]{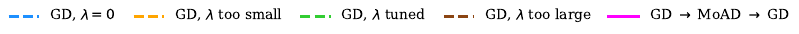}
\caption{Test accuracy on modular addition (quadratic and ReLU activations) and on MNIST, for GD at a fixed $\lambda$ (dashed, values in Appendix~\ref{app:grokking}) and for \algname{} with GD finish (solid line).}
\label{fig:grokking}
\end{figure*}
\section{Application to Weight Decay}\label{sec:weightdecay}
We have empirically shown that our approach solves \eqref{eq:tikhonov} with $\lambda^\star$ defined in \eqref{eq:max-lambda} for non-quadratic and stochastic problems. 
We now explain how this can be used for machine learning applications.
We focus on two settings in which weight decay (WD) plays an important role: induced penalties, where WD favors specific solutions (\textit{e.g.} sparse ones on diagonal networks, \citealt{hoff2017lasso}), and grokking \cite{power2022grokking}, where the generalization improvement induced by WD appears late in training \cite{liu2023omnigrok}. In both cases setting the weight-decay parameter $\lambda$ requires trial and error, so our approach comes as a promising alternative.
The experiments presented in this section are preliminary and small-scale. They use GD as base optimizer (with a brief discussion on extensions to Adam at the end). Our goal is to illustrate the mechanism rather than to reach state-of-the-art accuracy.

\subsection{Where Weight Decay Improves Generalization}\label{sec:earlystopping}

Here, $\eta$ is always chosen by the validation-based rule of Section~\ref{sec:eta} so that $\cL^\star+\eta$ is the training loss given by optimal early stopping (stopped when validation stops improving).
WD (with appropriately selected $\lambda$)  can improve upon  early stopping only for problems where the regularization path induced by WD is not the path already followed by vanilla GD. 
On least squares the two are close \citep{ali2019continuous}: on our ridge regression problem, the best $\lambda$ of an expensive grid search improves the validation loss of early stopping by less than $6\%$ (see Table~\ref{tab:headroom} in Appendix~\ref{app:headroom}).
The gain is however significant on diagonal networks $U\odot V$, where WD on $(U,V)$ is known to act as an $\ell_1$ penalty on $U\odot V$ \cite{hoff2017lasso}. There \algname{} improves generalization close to what the best grid-searched $\lambda$ achieves, without tuning $\lambda$ (Figure~\ref{fig:headroom} and Appendix~\ref{app:headroom}). We note that it does not beat a perfectly tuned $\lambda$. The interest lies in the fact that no  tuning (and thus no grid search) is needed.

\subsection{Towards Accelerating Grokking}\label{sec:grokking}
  
As previously said, grokking describes the phenomenon where a model fits the training set (reaching 100\% accuracy but non-zero loss in classification) and only generalizes many iterations later, often suddenly \cite{power2022grokking}. 
Grokking is related to low-norm solutions \cite{varma2023explaining, musat2025geometry}, and occurs even without regularization \cite{kumar2024grokking, prieto2025grokking} but faster with weight decay \cite{gromov2023grokking}.
While WD accelerates grokking, taking $\lambda$ too small delays generalization \cite{lyu2024dichotomy, boursier2025grokking}, as $\lambda\norm{\theta}^2$ stays small relative to $\cL(\theta)$ for a long time, and set too large the model under-fits the data (it is too regularized).
Grokking makes the choice of $\lambda$ even harder since many iterations must be performed before a run that has not grokked yet can be separated from one that never will.
    
  We take the experiment on training a two-layer neural network (with either quadratic or ReLU activations) for modular addition from \citet{gromov2023grokking}, where full-batch GD is used and we compare with \algname. We also train (in full-batch) the MLP of \citet{liu2023omnigrok} on $1000$ MNIST images.
  We run GD until  $100\%$ accuracy is reached on the training set and $\eta$ is set such that $\cL^\star+\eta$ is the training loss at the first iteration where this happens. 
  We then use \algname{} with this $\eta$ until the value of $\lambda_n$ stabilizes (\textit{i.e.}, changes by less than $1\%$ over $1000$ iterations). 
  Once $\lambda_n$ is stable, we finish with GD ($\lambda=0$). This last phase is empirical. 
  It further improves test accuracy, which is consistent with the implicit bias of GD towards low-norm solutions \cite{gunasekar2018characterizing, soudry2018implicit}. For GD the step size $\mu$ is tuned for each value of $\lambda$, as in Section~\ref{sec:protocol}.

  In Figure~\ref{fig:grokking}, we see that once 
  \algname{} starts updating $\lambda$, it triggers the grokking phenomenon much faster than non-optimally-tuned values of $\lambda$. We show the training curves in Appendix~\ref{app:grokking}.
  The test accuracy obtained by \algname{} matches that of a GD with tuned $\lambda$ on the three experiments of Figure~\ref{fig:grokking}.
  For ReLU networks, we note that grokking is slower than the tuned $\lambda$ (but faster than untuned ones), and finishing with GD helps. 
  The interest of \algname{} here is thus accelerating grokking without tuning $\lambda$. 
  Other accelerations proposed in the literature act on the gradients \cite{lee2024grokfast} or fix the weight norm \cite{liu2023omnigrok}, but they do not select $\lambda$.
	These are preliminary experiments suggesting that the ideas of this paper could be used to accelerate grokking. Whether this can be improved and transferred to the stochastic setting is a broad question which is left for future work.

 Another important extension revolves around Adam~\cite{kingma2015adam}. Indeed, grokking is mostly studied with AdamW \citep{liu2023omnigrok}, while our method is built on GD. 
 Unlike GD (which implicitly favors low-$\ell_2$-norm solutions), Adam is biased towards low-$\ell_\infty$-norm solutions on separable data \cite{zhang2024implicit}, and AdamW implicitly performs $\ell_\infty$-norm constrained optimization \cite{xie2024implicit}. WD thus plays a different role for Adam, where it reintroduces an $\ell_2$ penalty.
 Adam features momentum and adaptivity effects to which our theoretical analysis and motivation for the algorithm would not directly transfer. How to efficiently replace the GD steps of \algname{} by Adam steps is a substantial but promising extension, left for future work.

\section{Conclusion}\label{sec:conclusion}
We showed that rewriting the selection of the WD parameter $\lambda$ according to Morozov's principle turns the problem into finding a sub-optimality parameter $\eta$ that is often easier to set. 
We proposed \algname{}, an algorithm that tackles this formulation and finds a close-to-optimal WD parameter in a single pass for a large set of tasks. 
We proved the convergence of the method for quadratic loss functions. The proof is surprisingly technical even in this setting, and it remains open whether the analysis can go beyond this case. Yet our experiments suggest a positive answer.
This is a new approach, which we believe is of interest for machine learning applications, since $\eta$ can often be set on validation criteria. There \algname{} helps select WD parameters and preliminary experiments suggest it can accelerate grokking. That last part calls for extensions to other algorithms (notably Adam) and to grokking in the stochastic setting.

\FloatBarrier

\clearpage
\ificmlshowauthors
\section*{Acknowledgements}
Experiments presented in this paper were carried out using the PlaFRIM experimental testbed, supported by Inria, CNRS (LABRI and IMB), Universit\'e de Bordeaux, Bordeaux INP and Conseil R\'egional d'Aquitaine (see \url{https://www.plafrim.fr}).
\fi

\bibliographystyle{icml2027}
\bibliography{biblio}

\clearpage
\newpage
\appendix
\raggedbottom
\onecolumn
\section{Proofs}  
\subsection{Notation and Useful Identities} \label{sec:notation_annex}

\begin{enumerate}
	\item Least-squares loss: $\cL_X(\theta):=\|X\theta-y\|^2$, and $\cL=\cL_X$ throughout this section.
	\item Eigenvalues: $S>0$ and $s>0$ are the largest and smallest non-zero eigenvalues of $X^{\top}X$, respectively.
	\item $P:=\cL_X(0)-\cL^\star=\|y\|^2-\cL^\star=\|X\theta^\star_0\|^2$.
	\item $v(\theta) := \frac{1}{2}\nabla \cL_X(\theta) = X^{\top}(X\theta-y)$
	\item
	Along the algorithm we use the convention $X^{\top}(X \theta_n-y) = v(\theta_n)$, etc. We also denote $h_n = \frac12\nabla \cL_X^{\lambda_n}(\theta_n) = \frac{1}{2}\nabla \cL(\theta_n) + \frac{1}{2}\lambda_n \nabla \cR(\theta_n) = X^{\top}(X\theta_n-y) + \lambda_n \theta_n$. 
	\item Difference w.r.t. solution: $\delta\theta = \theta-\theta^\star$ and $\delta\lambda = \lambda-\lambda^\star$. Along the iterates, we write $\delta\theta_n :=\theta_n-\theta^\star$ and $\delta\lambda_n:=\lambda_n-\lambda^\star$.
	\item Intermediate point: $\tilde{\theta} = \theta - \mu \nabla \cL_X(\theta) = \theta - 2\mu v(\theta)$.
\item We define the following Lyapunov function 	$\Phi(\theta) := \cR(\theta)-\cR(\theta^\star)$
\end{enumerate}
	
When $\cR(\theta) = \norm{R\theta}^2 $ where $R$ is a matrix such that $R^{\top} R$ has full rank $d$ and $X^{\top}X$ full rank, for any $\lambda\geq 0$, the minimizer of $\cL_X^\lambda$ has the closed form:
	\begin{equation}\label{eq::closedformTheta}
		\theta_\lambda^\star =(X^{\top}X + \lambda R^{\top}R)^{-1}X^{\top}y,
	\end{equation}
	and in particular the solution of the non-regularized loss is
	\begin{equation}
		\theta_0^\star = (X^{\top} X)^{-1}X^{\top}y.
	\end{equation}

	We have the following identities for the gradients:
	\begin{align*}
		\nabla \cL_X(\theta) &= 2X^{\top}(X\theta-y)
		\\
		\nabla \cR(\theta) &= 2 R^{\top} R\theta
	\end{align*} 

The following lemma gives a useful decomposition of the loss.
	\begin{lemma} \label{lem:useful_id} In the setting described above, we have
\begin{equation}\label{eq::LX2}
		\cL_X(\theta) = \norm{ X(\theta - \theta_0^\star) }^2 + \cL^\star,
	\end{equation}
\begin{align*}
		\mbox{where } \ \cL^\star &=  \norm{y}^2 - \norm{X\theta_0^\star}^2.
	\end{align*}

\end{lemma}
\begin{proof}
 
For the first identity,	
	\begin{align*}
		\cL_X(\theta) = \norm{X\theta - y}^2 &= \norm{X(\theta-\theta_0^\star) + (X\theta_0^\star - y)}^2 
		\\&= 
		\norm{X(\theta-\theta_0^\star)}^2 + \norm{(X\theta_0^\star - y)}^2 + 2 \langle X(\theta-\theta_0^\star) , X\theta_0^\star - y \rangle
		\\&= 	\norm{X(\theta-\theta_0^\star)}^2 + \cL^\star +  \langle \theta-\theta_0^\star , \underbrace{2 X^{\top}(X\theta_0^\star - y)}_{=\nabla \cL_X(\theta_0^\star)=0} \rangle.
	\end{align*}
	
	Finally by using again $\nabla \cL_X(\theta_0^\star)=0 \iff X^{\top}X\theta_0^\star = X^{\top}y$, we have:
	\begin{align*}
		\cL^\star &= \norm{X\theta_0^\star - y}^2 = \norm{X\theta_0^\star}^2 + \norm{y}^2 - 2 \langle X\theta_0^\star,y \rangle 
		\\& = \norm{X\theta_0^\star}^2 + \norm{y}^2 - 2 \langle \theta_0^\star,X^{\top}y \rangle = \norm{X\theta_0^\star}^2 + \norm{y}^2 - 2 \langle \theta_0^\star,X^{\top}X\theta_0^\star\rangle =  \norm{y}^2 - \norm{X\theta_0^\star}^2.
	\end{align*}

\end{proof}

We give the exact expression and solution of $g_n({\lambda})$ in the quadratic case.

\begin{lemma}[Polynomial expression on the boundary]\label{lem::polyroot}
	 Consider the quadratic case. Let $\theta_n\in\partial \etalevelset$,  we have $g_n(\lambda) = 0$ 
	equivalent to 
	
	\begin{equation}\label{eq::2ndorderPoly}
		a_n \lambda ^2 + b_n \lambda - c_n = 0,
	\end{equation}
	where
	$$
	a_n :=4 \mu^2\|XR^{\top}R\theta_n\|^2, \quad  b_n := -4\mu \langle  X^{\top}(X\tilde \theta_n -y),R^{\top}R \theta_n\rangle, \quad c_n := \eta-\bigl(\cL(\tilde\theta_n)-\cL^\star\bigr).
	$$
	The largest root of \eqref{eq::2ndorderPoly} is given by
$$
\lambda_{\mathrm{root}}  = \frac{ -b_n + \sqrt{ b_n^2 + 4a_n c_n}}{2a_n} ,
$$

\end{lemma}

\begin{proof}

Using \eqref{eq:model}, we have
\begin{equation}
	g_n(\lambda)= \lambda^2 \frac12\langle d_n,\nabla^2\cL(\tilde\theta_n)\,d_n\rangle
	+ \lambda  \langle\nabla\cL(\tilde\theta_n),d_n\rangle -(\eta-\bigl(\cL(\tilde\theta_n)-\cL^\star\bigr))
\end{equation}
as $d_n = - \mu \nabla \cR(\theta_n) =  -2 \mu R^{\top}R \theta_n $ and $\nabla^2 \cL = 2X^{\top}X$ we have 
\begin{equation}
a_n := \frac12\langle d_n,\nabla^2\cL(\tilde\theta_n)\,d_n\rangle = \mu^2\langle 2 R^{\top}R \theta_n,X^{\top}X 2 R^{\top}R \theta_n \rangle = 4 \mu^2\|XR^{\top}R\theta_n\|^2
\end{equation}
Replacing the values of the gradients for $b_n$ gives
\begin{equation}
b_n :=  \langle\nabla\cL(\tilde\theta_n),d_n\rangle  = -4\mu \langle  X^{\top}(X\tilde \theta_n -y),R^{\top}R \theta_n \rangle.
\end{equation}

\end{proof}

\subsection{Comment on Assumption~\ref{ass:problem}} \label{sec:comment_ass}
This assumption is required to make the problem non-trivial. Indeed, in the quadratic case, when $\lambda \to +\infty$, we have  $\theta^\star_\lambda =(X^{\top}X + \lambda R^{\top}R)^{-1}X^{\top}y \to 0$ so $\cL(\theta_\lambda^\star) = \norm{X(X^{\top}X + \lambda R^{\top}R)^{-1}X^{\top}y - y}^2 \to \norm{y}^2$.
	Hence, if we assume that $P\leq \eta \iff \norm{y}^2 \leq \eta+\cL^\star$, then we could take $\lambda=+\infty$ and still have $\cL_X(\theta^\star_{+\infty}) - \cL^\star\leq \eta$, which makes the problem trivial. 
	
	On the other-hand, under Assumption~\ref{ass:problem}, there exists an optimal $\lambda>0$ such that $\cL_X(\theta_\lambda^\star) - \cL^\star = \eta$, see Proposition~\ref{prop:equivalence} and its proof. 

\subsection{Proof of Proposition~\ref{prop:equivalence}}  \label{sec:proof_equivalence}

\begin{proof}[Proof of Proposition~\ref{prop:equivalence}] 
Let $(u_i)_{i=1}^d$ be an orthonormal eigenbasis of $X^{\top}X$,
with corresponding eigenvalues $\sigma_i>0$, and write
\[
\theta_0^\star=\sum_{i=1}^d a_i u_i.
\]
Since $X^{\top}y=X^{\top}X\theta_0^\star$ and $R^{\top}R=I_d$,
the closed form~\eqref{eq::closedformTheta} gives
\[
\theta_\lambda^\star
=(X^{\top}X+\lambda I_d)^{-1}X^{\top}X\theta_0^\star
=\sum_{i=1}^d
  \frac{\sigma_i}{\sigma_i+\lambda}a_i u_i.
\]
Therefore,
\[
\theta_\lambda^\star-\theta_0^\star=\sum_{i=1}^d
  \left(\frac{\sigma_i}{\sigma_i+\lambda}-1 \right)a_i u_i
=-\sum_{i=1}^d
  \frac{\lambda}{\sigma_i+\lambda}a_i u_i.
\]
Using~\eqref{eq::LX2}, we obtain
\[
f(\lambda)
=\norm{X(\theta_\lambda^\star-\theta_0^\star)}^2
=\sum_{i=1}^d
  \sigma_i a_i^2
  \left(\frac{\lambda}{\sigma_i+\lambda}\right)^2.
\]
Notice that such computations are classical in inverse problems (see, \textit{e.g.}, \citealt{vogel2002computational}).

The last expression shows that $f$ is continuous on $[0,+\infty)$,
that $f(0)=0$, and that
\[
\lim_{\lambda\to+\infty}f(\lambda)
=\sum_{i=1}^d\sigma_i a_i^2
=\norm{X\theta_0^\star}^2=P.
\]
Moreover, for every $\lambda>0$,
\[
f'(\lambda)
=2\lambda\sum_{i=1}^d
  \frac{\sigma_i^2a_i^2}{(\sigma_i+\lambda)^3}
>0,
\]
because $P>\eta>0$ implies that at least one $a_i$ is nonzero.
Together with $f(\lambda)>f(0)=0$ for every $\lambda>0$,
this proves that $f$ is strictly increasing on $[0,+\infty)$.

Since $0<\eta<P$, continuity and strict monotonicity imply
that there exists a unique $\lambda^\star>0$ satisfying
$f(\lambda^\star)=\eta$, and that
$f(\lambda)\leq\eta$ holds exactly when
$0\leq\lambda\leq\lambda^\star$.

To show the equivalence with problem~\eqref{eq:constrained}: remark that  \eqref{eq:constrained} minimizes a strongly convex function on a non-empty compact convex set so it has a unique minimizer $\bar{\theta}$. Moreover since there exists at least one point (\textit{e.g.}, $\theta_0^\star$) where $\cL(\theta) < \cL^\star + \eta$ then the KKT conditions are necessary and sufficient at $\bar{\theta}$ so there exists $\nu\geq 0$ such that 
$$	
	\nabla \cR(\bar{\theta}) + \nu \nabla (\cL(\bar{\theta})- (\cL^\star+\eta)) = 0 
	\iff 
	2\bar{\theta} +2 \nu v(\bar{\theta}) = 0 \iff \bar{\theta} = -\nu v(\bar{\theta}).
$$
We cannot have $\nu=0$ otherwise $\bar{\theta}=0$ which is not in $\etalevelset$ as proven before. So $\nu>0$, we set $\lambda = 1/\nu$ and obtain 
$$
	X^{\top}(X\bar{\theta}-y) = -\lambda \bar{\theta}\iff (X^{\top}X + \lambda I_d)\bar{\theta} = X^{\top}y.
$$
So $\bar{\theta} = \theta^\star_{\lambda}\in\partial \etalevelset$. But we just proved above that there exists a unique couple $(\lambda^\star,\theta^\star_{\lambda^\star})$ such that $\theta^\star_{\lambda^\star}$  belongs to $\partial \etalevelset$ (with  $\cL_X(\theta^\star) = \cL^\star + \eta$). So necessarily $\lambda=\lambda^\star$ and $\bar{\theta} = \theta^\star$.

\end{proof}

A direct consequence of this proof is that, for $R^{\top}R = I_d$, we have the KKT condition
\begin{equation}\label{eq::KKTatThetastar}
	v(\theta^\star) = X^{\top}(X\theta^\star-y) = -\lambda^\star\theta^\star.
\end{equation}

Note that this result is straightforwardly extended to generic invertible $R$ in Section~\ref{sec::invertible_R}.

\subsection{Proof of Theorem~\ref{thm:main}} \label{sec:proof_main_thm}
The proof of Theorem~\ref{thm:main} relies on a few ingredients: first guarantee the convergence in the first phase outside of $E_\eta$ by classical results for $n \leq n_0$. Then guarantee that $\theta_n \in \partial E_\eta$ for $n\geq n_0+1$ and prove the convergence of both $\theta_n$ and $\lambda_n$. We begin by providing the intermediate results before giving the final proof of Theorem~\ref{thm:main}. 

We begin with the convergence in the first phase.
\begin{lemma}[Convergence outside of $E_\eta$] \label{lem:convergence_phase1}
Let $0< \mu < \frac{1}{2S}$. Assume that $\theta_0\not\in E_\eta$. Consider the smallest $n_0$ such that $\cL_X(\theta_{n_0})\leq \eta + \cL^\star$ ($\theta_{n_0} \in E_\eta$) then 
\begin{equation} \label{eq::def_n0}
	n_0 \leq \left\lceil{\frac{1}{2}\log\left(\frac{\eta}
{\cL_X(\theta_0) - \cL^\star}\right) \frac{1}{\log(1-2\mu s)}}\right\rceil< +\infty.
\end{equation}
Moreover for any  $n\leq n_0$,
\begin{equation}\label{eq::ratePhase1}
	\cL_X(\theta_n) - \cL^\star \leq (1-2\mu s)^{2n} (\cL_X(\theta_0) - \cL^\star).
\end{equation}
\end{lemma}
\begin{proof} 
Before entry, $\lambda_n=0$ and $\nabla\cL_X(\theta)=2X^{\top}(X\theta-y)$, so that $\theta_{n+1}-\theta_0^\star=(I-2\mu X^{\top}X)(\theta_n-\theta_0^\star)$, while $\cL_X(\theta)-\cL^\star=\|X(\theta-\theta_0^\star)\|^2$. In a basis of eigenvectors of $X^{\top}X$, each component of $\theta_n-\theta_0^\star$ associated with an eigenvalue $\sigma\in[s,S]$ is multiplied at each step by $1-2\mu\sigma\in(0,1-2\mu s]$, since $\mu<\frac{1}{2S}$. Hence $\cL_X(\theta_n)-\cL^\star\le(1-2\mu s)^{2n}(\cL_X(\theta_0)-\cL^\star)$, which is \eqref{eq::ratePhase1}, and \eqref{eq::def_n0} follows by taking the smallest $n$ for which the right-hand side is below $\eta$. For general smooth strongly convex functions the rate is $(1-2\mu s)^n$, see e.g.~\cite{garrigos2023handbook}. 
\end{proof}
We then show that for $n \geq n_0+1$ from Lemma~\ref{lem:convergence_phase1}, $\theta_n \in \partial E_\eta$.
\begin{lemma}[Stability in $\partial E_\eta$] \label{lem::entryBoundary}
Let $0<\mu < \frac{1}{2S}$. Let $n \geq n_0 +1$ with $n_0$ given by Lemma~\ref{lem:convergence_phase1}. Then $\theta_{n} \in \partial  E_\eta$.
\end{lemma}
\begin{proof}
We prove this by induction.

Base case: By Lemma~\ref{lem:convergence_phase1}, $\theta_{n_0} \in E_\eta$. We have, as $\mu <\frac{1}{2S} $ that $g_{n_0}(0) = \cL(\tilde \theta_{n_0} )- \cL^\star -\eta \leq (1-2 \mu s)^2  (\cL(\theta_{n_0})-\cL^\star)-\eta \leq ((1-2 \mu s)^2-1)  \eta=-4\mu s(1-\mu s)\eta <0$.
As $g_{n_0}$ is a second degree polynomial with positive leading coefficient, and $g_{n_0}(0) < 0$ it has a unique positive root $\lambda_{n_0}$  and    $\cL(\theta_{n_0+1}) = \cL(\tilde \theta_{n_0} 
+\lambda_{n_0}d_{n_0} )  = \cL^\star +\eta$. 

Now supposing that $\theta_n \in \partial E_\eta$ for $n \geq n_0 +1$, using the same argument gives $\tilde{\theta}_n \in E_\eta$ and $\theta_{n+1}\in \partial E_\eta $.

\end{proof}

We need the following bounds for the rest of the proof. 

\begin{lemma}\label{lem::boundedR}Suppose  Assumptions~\ref{ass:problem} and~\ref{ass:identityReg} are verified.
For every $\theta\in E_\eta$, we have
\[
0<\rho_-:=\frac{(\sqrt P-\sqrt\eta)^2}{S}
\leq\cR(\theta)
\leq\rho_+:=\frac{(\sqrt P+\sqrt\eta)^2}{s}.
\]
If additionally $\theta\in\partial \etalevelset$, then
\[
0<s\eta\leq\norm{v(\theta)}^2\leq S\eta.
\]
\end{lemma}
\begin{proof}
For $\theta\in \etalevelset$, $\norm{X(\theta-\theta_0^\star)}\leq\sqrt\eta$.
The triangle and reverse triangle inequalities give
\[
0<\sqrt P-\sqrt\eta
\leq\norm{X\theta}\leq\sqrt P+\sqrt\eta.
\]
Since $s\norm{\theta}^2\leq\norm{X\theta}^2\leq S\norm{\theta}^2$
and $\cR(\theta)=\norm{R\theta}^2 = \norm{\theta}^2$, this proves the first assertion.
For $\theta\in\partial \etalevelset$, $\norm{X(\theta-\theta_0^\star)}^2=\eta$, and
\[
s\norm{X(\theta-\theta_0^\star)}^2
\leq\norm{X^{\top}X(\theta-\theta_0^\star)}^2
=\norm{v(\theta)}^2
\leq S\norm{X(\theta-\theta_0^\star)}^2.
\]
\end{proof}

One of the main ingredients for convergence is that in the phase where $\theta_n \in \partial E_\eta$ we can precisely bound $\lambda_n$ thanks to the following lemma. 

\begin{lemma}\label{lem::boundLambdaMu}
Suppose Assumptions~\ref{ass:problem} and~\ref{ass:identityReg} are verified
 and
$X^\top X$ is invertible. 
Assume that
\[
0<\mu\leq\min\Bigl\{\frac{1}{4S},\ \frac{\sqrt{P}-\sqrt{\eta}}{4S\sqrt{\eta}}\Bigr\},
\]
then for all $n\geq n_0+1$, 
	\begin{equation}\label{eq::boundLambdaMu}
		0 < \lambda_n < \frac{1}{2\mu}.
	\end{equation}
\end{lemma}

\begin{proof}
	Set $t_n = 2\mu \lambda_n$ so that $\mu\lambda_n\nabla \cR(\theta_n) = 2 \mu \lambda_n R^{\top}R\theta_n = t_n \theta_n$. We have shown that $\tilde{\theta}_n$ and $\theta_{n+1} =\tilde{\theta}_n - t_n\theta_n \in E_\eta$. Since $E_\eta$ is convex (as a sublevel set of a convex function), all the points on the segment between $\tilde{\theta}_n$ and $\theta_{n+1}$ are in $E_\eta$, that is $\tilde{\theta}_n - t\theta_n \in E_\eta$ for all $t\in[0,t_n]$.
	
	Assume by contradiction that $t_n = 2 \mu \lambda_n \geq 1$, then for $t=1$ we get $\tilde{\theta}_n - \theta_n\in E_\eta$ or equivalently, $-2\mu X^{\top}(X \theta_n-y)\in E_\eta$ and $	\cL_X(-2\mu X^{\top}(X \theta_n-y)) \leq \cL^\star + \eta$.

	On the one hand $\norm{X X^{\top}(X \theta_n-y)}\leq \sqrt{S}\norm{X^{\top}(X \theta_n-y)} \leq S \sqrt{\eta}$ (as shown in Lemma~\ref{lem::boundedR}). So using~\eqref{eq::LX2}, the hypothesis on $\mu$ (implying $2\mu \norm{X X^{\top}(X \theta_n-y)}\leq \frac{1}{2} (\sqrt{P}-\sqrt{\eta})$) and Assumption~\ref{ass:problem} (\textit{i.e.}, $P > \eta$), we have

	\begin{equation}
\begin{split}
\eta \geq \cL_X(-2\mu X^{\top}(X \theta_n-y))- \cL^\star &= \norm{X\theta_0^\star + 2\mu XX^{\top}(X \theta_n-y)}^2\geq \left(\norm{X\theta_0^\star} - 2\mu \norm{X X^{\top}(X \theta_n-y)}\right)^2\\
& \geq (\sqrt{P} - \frac{1}{2}(\sqrt{P}-\sqrt{\eta}))^2 \geq \frac{1}{4}(\sqrt{P}+\sqrt{\eta})^2 > \eta.
\end{split}
\end{equation}

which is a contradiction. We deduce that $t_n<1$ and $2\mu\lambda_n<1$.
\end{proof}
We give an additional Lemma giving useful identities.
\begin{lemma}\label{lem::useful_boundary}
Under Assumptions~\ref{ass:problem} and~\ref{ass:identityReg}, for every $\theta\in\partial \etalevelset$, with $\delta\theta=\theta-\theta^\star$, we have 

\[
2\langle v(\theta^\star),\delta\theta\rangle
=-\norm{X\delta\theta}^2,
\qquad
\langle\theta^\star,\delta\theta\rangle
=\frac{\norm{X\delta\theta}^2}{2\lambda^\star}\geq0.
\]

and 
\begin{equation}
	\Phi(\theta)= \norm{\theta}^2 - \norm{\theta^\star}^2 = \norm{\delta\theta}^2 + \frac{\norm{X\delta\theta}^2}{\lambda^\star}.
\end{equation}

So in particular
\begin{equation} \label{eq::eq_Lyap}
\norm{\delta\theta}^2 \leq \Phi(\theta) \leq  \norm{\delta\theta}^2 \left(1+\frac{S}{\lambda^\star}\right)
\end{equation}

\end{lemma}
\begin{proof}

Since $\theta$ and $\theta^\star$ belong to $\partial \etalevelset$, equation~\eqref{eq::LX2} gives
\begin{align*}
0&=\cL_X(\theta)-\cL_X(\theta^\star)\\
 &=\norm{X\delta\theta}^2
 +2\langle X(\theta^\star-\theta_0^\star),X\delta\theta\rangle\\
 &=\norm{X\delta\theta}^2
 +2\langle v(\theta^\star),\delta\theta\rangle.
\end{align*}

The second identity follows from
$v(\theta^\star)=-\lambda^\star\theta^\star$ in~\eqref{eq::KKTatThetastar}.

The last results immediately follow by introducing $\theta = \delta \theta + \theta^\star$ and developing  the norms.

\end{proof}

We can now prove the  geometric convergence once the iterates enter $\partial E_\eta$. 

\begin{proposition}[Geometric convergence on $\partial E_\eta$]
\label{prop:geometric-boundary}
Suppose Assumptions~\ref{ass:problem} and~\ref{ass:identityReg} are verified  and  assume
\[
0<\mu\leq
\min\left\{
\frac{1}{4S},
\frac{\sqrt{P}-\sqrt{\eta}}{4S\sqrt{\eta}}
\right\}.
\]
Then, for every $n\geq n_0+1$,
\[
\Phi(\theta_{n+1})
\leq (1-\mu s)\Phi(\theta_n).
\]
Consequently, with
\[
q:=1-\mu s\in(0,1)
\qquad\text{and}\qquad
K:=1+\frac{S}{\lambda^\star},
\]
we have
\[
\|\delta\theta_n\|
\leq q^{(n-n_0-1)/2}
\sqrt{\Phi(\theta_{n_0+1})}
\leq \sqrt{K}\,q^{(n-n_0-1)/2}
\|\delta\theta_{n_0+1}\|.
\]
\end{proposition}

\begin{proof}
For every \(n\ge n_0+1\), both \(\theta_n\) and
\(\theta_{n+1}\) belong to \(\partial \etalevelset\). Recall that
$\theta_{n+1}=\theta_n-2\mu h_n$
and
$h_n=X^\top(X\theta_n-y)+\lambda_n\theta_n.
$
We have 
\begin{align*}
\Phi(\theta_n)-\Phi(\theta_{n+1})= 	\cR_{n}-  \cR_{n+1} &=  \|R \theta_n\|^2 - \|R \theta_n\|^2  + 4\mu \langle R \theta_n, R h_n  \rangle - 4\mu^2\|R h_n\|^2 \\
&  =  4\mu  \langle R h_n, R \theta_n  \rangle - 4\mu^2 \|R h_n\|^2
\end{align*}
Since $R^{\top}R = I $, we have, $\|R \cdot\| = \|\cdot\|$ and 
\begin{equation} \label{eq::Phi_dec}
\Phi(\theta_n)-\Phi(\theta_{n+1})
=
4\mu\langle\theta_n,h_n\rangle
-
4\mu^2\|h_n\|^2.
\end{equation}
We remark, using the fact that $\theta_{n+1} \in \partial \etalevelset$, that we have 
	\begin{equation} \label{eq:argument1}
\begin{split}
\|X\theta_{n+1} -y\|^2 &= \|X\theta_{n} -y\|^2 \\
\|X(\theta_{n}-2\mu h_n) -y\|^2 &= \|X\theta_{n} -y\|^2 \\
4 \mu^2\|X h_n\|^2 - 4 \mu  \langle X h_n, X\theta_n-y \rangle &= 0\\
4 \mu^2\|X h_n\|^2 - 4 \mu  \langle  h_n, v_n \rangle &= 0\\
 4 \mu  \langle  h_n, v_n \rangle -4 \mu^2\|X h_n\|^2  &= 0. \\
\end{split}
\end{equation}
Multiplying~\eqref{eq::Phi_dec} by \(\lambda_n\) and adding this last equality, we obtain
\[
\lambda_n(\Phi(\theta_n)-\Phi(\theta_{n+1}) )
=
4\mu\left[
    (1-\mu\lambda_n)\|h_n\|^2
    -
    \mu\|Xh_n\|^2
\right].
\]
By Lemma~\ref{lem::boundLambdaMu}, \(0<\mu\lambda_n<1/2\).
Since \(\mu S\le 1/4\) by hypothesis and
\(\|Xh_n\|^2\le S\|h_n\|^2\), it follows that
\begin{equation}
\label{eq:boundary-lyapunov-decrease}
\Phi(\theta_n)-\Phi(\theta_{n+1})\ge \frac{4\mu}{\lambda_n}\left(\frac{1}{2} \|h_n\|^2 - \frac{1}{4} \|h_n\|^2 \right)
=
\frac{\mu}{\lambda_n}\|h_n\|^2.
\end{equation}

We now bound the right-hand side in terms of \(\Phi(\theta_n)\). Recall that $\delta\theta_n=\theta_n-\theta^\star$.
Using the KKT condition
\[
X^\top(X\theta^\star-y)
=-\lambda^\star\theta^\star,
\]
we obtain
\[
h_n=X^\top X\delta\theta_n
+\lambda_n\delta\theta_n
+(\lambda_n-\lambda^\star)\theta^\star.
\]
Hence,
\begin{align*}
\langle h_n,\delta\theta_n\rangle
&=\|X\delta\theta_n\|^2
+\lambda_n\|\delta\theta_n\|^2+
(\lambda_n-\lambda^\star)
\langle\theta^\star,\delta\theta_n\rangle.
\end{align*}

By Lemma~\ref{lem::useful_boundary}, we have
\[
\langle\theta^\star,\delta\theta_n\rangle
=\frac{\|X\delta\theta_n\|^2}{2\lambda^\star}.
\]
Therefore,
\begin{align*}
\langle h_n,\delta\theta_n\rangle
&=\frac{1}{2}\|X\delta\theta_n\|^2+\lambda_n\left(
\|\delta\theta_n\|^2
+\frac{\|X\delta\theta_n\|^2}
{2\lambda^\star}
\right).
\end{align*}

Assume first that $\delta\theta_n\neq 0$.
Using the Cauchy--Schwarz inequality and
the inequality $(a+b)^2\geq 4ab$ with $a=\frac{1}{2}\|X\delta\theta_n\|^2$ and $b=\lambda_n\left(
\|\delta\theta_n\|^2
+\frac{\|X\delta\theta_n\|^2}
{2\lambda^\star}
\right)$, we deduce that
\begin{align*}
\frac{\|h_n\|^2}{\lambda_n}
&\geq
\frac{\langle h_n,\delta\theta_n\rangle^2}
{\lambda_n\|\delta\theta_n\|^2}\\
&\geq
\frac{\|X\delta\theta_n\|^2}
{\|\delta\theta_n\|^2}
\left(
2\|\delta\theta_n\|^2
+\frac{\|X\delta\theta_n\|^2}
{\lambda^\star}
\right)\\
&\geq
s\left(
\|\delta\theta_n\|^2
+\frac{\|X\delta\theta_n\|^2}
{\lambda^\star}
\right)\\
&=s\Phi(\theta_n),
\end{align*}
where the last equality follows from Lemma~\ref{lem::useful_boundary}.

If $\delta\theta_n=0$, then $\Phi(\theta_n)=0$,
and the same inequality trivially holds.

Combining this estimate with \eqref{eq:boundary-lyapunov-decrease},
we conclude that
\[
\Phi(\theta_n)-\Phi(\theta_{n+1})
\geq \mu s\Phi(\theta_n),
\]
and therefore
\[
\Phi(\theta_{n+1})
\leq (1-\mu s)\Phi(\theta_n).
\]

Setting $q=1-\mu s\in(0,1)$ and iterating  between $n_0 + 1$ and $n$
this contraction inequality, we obtain
\[
\Phi(\theta_n)
\leq q^{n-n_0-1}\Phi(\theta_{n_0+1}).
\]
Finally, using
\[
\|\delta\theta_n\|^2
\leq \Phi(\theta_n)
\leq K\|\delta\theta_n\|^2,
\]
we obtain the stated convergence estimates.

\end{proof}

\begin{lemma}[Geometric convergence of $\lambda_n$]\label{cor::lambda-convergence}
Under the hypotheses and with the notation of
Proposition~\ref{prop:geometric-boundary}, set
\[
q:=1-\mu s
\]
and
\[
C_\mu:=
\frac{1}{\sqrt{\rho_-}}
\left(
\frac{1+\sqrt{q}}{2\mu}
+S+\lambda^\star
\right).
\]
Then, for every $n\geq n_0+1$,
\[
|\delta\lambda_n|
\leq C_\mu\sqrt{\Phi(\theta_n)}
\leq C_\mu q^{(n-n_0-1)/2}
\sqrt{\Phi(\theta_{n_0+1})}.
\]
In particular, $\lambda_n\to\lambda^\star$
geometrically.
\end{lemma}

\begin{proof}
By definition
\[
h_n=\frac{\theta_n-\theta_{n+1}}{2\mu}
=\frac{\delta \theta_n-\delta \theta_{n+1}}{2\mu}.
\]
Using the KKT relation~\eqref{eq::KKTatThetastar}, we also have
\begin{align*}
h_n
&=X^{\top}(X\theta_n-y)+\lambda_n\theta_n
  -X^{\top}(X\theta^\star-y)-\lambda^\star\theta^\star\\
&=X^{\top}X\delta\theta_n+\lambda_n\theta_n
  -\lambda^\star\theta^\star\\
&=X^{\top}X\delta\theta_n +\lambda^\star\theta_n-\lambda^\star\theta^\star+\lambda_n\theta_n
  -\lambda^\star\theta_n\\
&=(X^{\top}X+\lambda^\star I)\delta \theta_n
  +\delta\lambda_n\cdot\theta_n.
\end{align*}
Consequently, applying the triangle inequality on  $|\delta\lambda_n\cdot\theta_n|$ yields
\[
|\delta\lambda_n|\norm{\theta_n}
\leq\norm{h_n}+(S+\lambda^\star)\norm{\delta \theta_n}
\leq\frac{\norm{\delta \theta_n}+\norm{\delta \theta_{n+1}}}{2\mu}
 +(S+\lambda^\star)\norm{\delta \theta_n}.
\]
By Lemma~\ref{lem::boundedR}, $\norm{\theta_n}\geq\sqrt{\rho_-}>0$.
Moreover, Proposition~\ref{prop:geometric-boundary} and
\eqref{eq::eq_Lyap} give
\[
\norm{\delta \theta_n}\leq\sqrt{\Phi(\theta_n)},
\qquad
\norm{\delta \theta_{n+1}}\leq\sqrt{\Phi(\theta_{n+1})}
\leq\sqrt q\,\sqrt{\Phi(\theta_n)}.
\]
Combining these estimates yields
\[
|\delta\lambda_n|
\leq\frac{1}{\sqrt{\rho_-}}
\left(\frac{1+\sqrt q}{2\mu}+S+\lambda^\star\right)\sqrt{\Phi(\theta_n)}
=C_\mu\sqrt{\Phi(\theta_n)}.
\]
The geometric estimate follows from
$\Phi(\theta_n)\leq q^{n-n_0-1}\Phi(\theta_{n_0+1})$.
\end{proof}

\begin{proof}[Proof of Theorem~\ref{thm:main}]
If $\theta_0\in E_\eta$, then $n_0=0$.
Otherwise, Lemma~\ref{lem:convergence_phase1}  shows that $n_0$ is finite.

By Lemma~\ref{lem::entryBoundary} , we have
$\theta_n\in\partial E_\eta$
for every $n\geq n_0+1$.

Proposition~\ref{prop:geometric-boundary} , with $q=1-\mu s$, yields
\[
\|\theta_n-\theta^\star\|
\leq q^{(n-n_0-1)/2}
\sqrt{\Phi(\theta_{n_0+1})}.
\]
Moreover, Lemma~\ref{cor::lambda-convergence} gives
\[
|\lambda_n-\lambda^\star|
\leq C_\mu q^{(n-n_0-1)/2}
\sqrt{\Phi(\theta_{n_0+1})},
\]
where
\[
C_\mu=
\frac{1}{\sqrt{\rho_-}}
\left(
\frac{1+\sqrt{q}}{2\mu}
+S+\lambda^\star
\right).
\]
Recalling that
\[
\Phi(\theta_{n_0+1})
=\mathcal{R}(\theta_{n_0+1})
-\mathcal{R}(\theta^\star)
\]
concludes the proof.
\end{proof}

\begin{remark}
Note that the convergence rate could be improved, at the expense of a dependency on other problem parameters (like $\lambda^\star$). We chose to leave a convergence rate only dependent on $X$, as in classical results for quadratic optimization. 
\end{remark}

\subsection{Extension to Rank-Deficient $X^{\top}X$} \label{sec:rank_deficient}

In this section we drop the assumption that $X^{\top}X$ is invertible and suppose $R^{\top}R=I_d$. We show that the
preceding results apply to the component of the iterates in
$(\ker X)^\perp$, and then control their projection in $\ker X$.

Let $r=\mathrm{rank}(X) >0$, $H=(\ker X)^\perp=\mathrm{Im}(X^{\top})$, and let $\Pi$
be the orthogonal projection onto $H$. In this section, we set  $\theta_0^\star:=X^\dagger y$
where $X^\dagger$ denotes the Moore--Penrose pseudoinverse. The full set of  minimizers of $\cL$ is $\theta_0^\star+\ker X$.

For every $\theta=u+z$, with $u=\Pi\theta\in H$ and
$z=(I_d-\Pi)\theta\in\ker X$, we have $\cR(\theta)=\norm{u}^2+\norm{z}^2$ and,  with Lemma~\ref{lem:useful_id}, 
\[
\cL(\theta)=\cL(u) = \norm{X(u-\theta_0^\star)}^2 +\cL^\star.
\]
Consequently $E_\eta =E_H\oplus\ker X$, where
\[
E_H:=\{u\in H:\norm{X(u-\theta_0^\star)}^2\leq\eta\}.
\]
Although $E_\eta$ is generally unbounded, $E_H$ is a compact ellipsoid
in $H$. For $\lambda>0$, the regularized minimizer is still unique:
\[
\theta_\lambda^\star=(X^{\top}X+\lambda I_d)^{-1}X^{\top}y\in H.
\]
At $\lambda=0$ we use $\theta_0^\star = X^\dagger y$.

Decompose the iterates as
\[
u_n:=\Pi\theta_n,\qquad z_n:=(I_d-\Pi)\theta_n.
\]
We have 
\begin{equation}
\begin{split}
\theta_{n+1}&=\theta_n-2\mu\bigl(X^{\top}(X\theta_n-y)+\lambda_n\theta_n\bigr)\\
u_{n+1} + z_{n+1} &= u_{n} + z_{n} -2\mu\bigl(X^{\top}(X(u_{n} + z_{n})-y)+\lambda_n(u_{n} + z_{n})\bigr). \\
\end{split}
\end{equation}
Using the fact that $z_n \in \ker X$ and that $X^{\top}(X u_n-y) \in (\ker X)^\perp$, this equality is equivalent to 
\begin{equation}\label{eq::rank_split}
u_{n+1}=u_n-2\mu\bigl(X^{\top}(Xu_n-y)+\lambda_nu_n\bigr),
\qquad
z_{n+1}=(1-2\mu\lambda_n)z_n.
\end{equation}
Moreover the second degree polynomial $g_n$ used to select $\lambda_n$ satisfies
\[
g_n(\lambda)
=\cL_X\bigl(u_n-2\mu X^{\top}(Xu_n-y)-2\mu\lambda u_n\bigr)
 -(\cL^\star+\eta).
\]
As $X$ is full rank on $H$, this is exactly  the algorithm of the previous sections with the same convergence guarantees on $u_n$. 

Since $0<\eta<P$, Proposition~\ref{prop:equivalence}, applied
to this reduced problem, gives a unique $\lambda^\star>0$ such that
\[
\cL_X(\theta_{\lambda^\star}^\star)-\cL^\star=\eta.
\]
Set $\theta^\star:=\theta_{\lambda^\star}^\star\in H$.
The convex reformulation also applies on $H$, so $\theta^\star$
is the unique minimum-norm point of $E_H$. 

\begin{proposition}[Convergence in $(\ker X)^\perp$]\label{cor::conv_Xgen}
Suppose Assumptions~\ref{ass:problem} and~\ref{ass:identityReg} are verified and assume 
\[
0<\mu\leq\min\left\{\frac1{4S},
\frac{\sqrt P-\sqrt\eta}{4S\sqrt\eta}\right\}.
\]
Set $n_0:=\inf\{n\geq0:u_n\in E_H\}$ and
\[
 \Psi(\theta_n):=\norm{u_n}^2-\norm{\theta^\star}^2,
\]
and
\[
q:=1-\mu s\in(0,1),
\]
where $s$ is the smallest strictly positive
eigenvalue of $X^\top X$.

Then $n_0<\infty$, and for $n \geq n_0+1$,  $u_n\in\partial_H E_H = \{ u \in H : \cL(u) -\cL^\star = \eta \}$, 
\begin{equation}\label{eq::rank_range_rates}
\begin{split}
\Psi(\theta_n)&\leq q^{n-n_0-1}\Psi(\theta_{n_0+1}),\\
\norm{u_n-\theta^\star}&\leq q^{(n-n_0-1)/2}\sqrt{\Psi(\theta_{n_0+1})},\\
|\lambda_n-\lambda^\star|
&\leq C_\mu^H q^{(n-n_0-1)/2}\sqrt{\Psi(\theta_{n_0+1})};
\end{split}
\end{equation}
with 
\[
C_\mu^H :=
\frac{1}{\sqrt{\rho_-}}
\left(
\frac{1+\sqrt{q}}{2\mu}
+S+\lambda^\star
\right),
\qquad
\rho_-:=\frac{(\sqrt{P}-\sqrt{\eta})^2}{S},
\]
and
\begin{equation}\label{eq::rank_parameter_bound}
0<2\mu\lambda_n<1.
\end{equation}
\end{proposition}
\begin{proof}
Applying Theorem~\ref{thm:main},
Proposition~\ref{prop:geometric-boundary}, and
Lemma~\ref{cor::lambda-convergence} to the reduced problem
on $H$ gives the convergence
estimates. Since the smallest and largest eigenvalues
of the restriction of $X^\top X$ to $H$ are $s$ and $S$,
respectively, the constant $C_\mu^H$ is given by the
expression above. Finally,
Lemma~\ref{lem::boundLambdaMu}, applied on $H$, gives the last bound.
\end{proof}
We deduce the following convergence theorem. 

\begin{theorem}[Convergence for rank-deficient $X$]
\label{thm::rank_deficient}
Suppose Assumptions~\ref{ass:problem} and~\ref{ass:identityReg} are verified, and assume
\[
0<\mu\leq
\min\left\{
\frac{1}{4S},
\frac{\sqrt{P}-\sqrt{\eta}}{4S\sqrt{\eta}}
\right\}.
\]
Let $s$ denote the smallest strictly positive
eigenvalue of $X^\top X$, and set
\[
q:=1-\mu s\in(0,1).
\]

Then the iterates of Algorithm~\ref{alg:method} verify that $\theta_n\to\theta^\star$
and $\lambda_n\to\lambda^\star$ geometrically.
More precisely, for every $n\geq n_0+1$,
\[
|\lambda_n-\lambda^\star|
\leq C_\mu^H q^{(n-n_0-1)/2}
\sqrt{\Psi(\theta_{n_0+1})}.
\]

Moreover, there exists an index $M\geq n_0+1$
such that, with
$\gamma:=1-\mu\lambda^\star\in(0,1)$, for all $n\geq M$,
\[
\norm{z_n}\leq\gamma^{n-M}\norm{z_M},
\qquad
\norm{\theta_n-\theta^\star}^2
\leq q^{n-({n_0+1})}\Psi(\theta_{n_0+1})+\gamma^{2(n-M)}\norm{z_M}^2.
\]

The index $M$ can be chosen to satisfy
\[
C_\mu^H q^{(M-({n_0+1}))/2}\sqrt{\Psi(\theta_{n_0+1})}\leq\lambda^\star/2.
\]
\end{theorem}

\begin{proof}
Proposition~\ref{cor::conv_Xgen}, with $q=1-\mu s$, gives geometric convergence of $u_n$ and $\lambda_n$.
Before entry into $E_\eta$, $\lambda_n=0$, so $z_n$ stays constant.
For $n\geq {n_0+1}$, equations~\eqref{eq::rank_split}
and~\eqref{eq::rank_parameter_bound} imply
\[
z_n=\left(\prod_{k={n_0+1}}^{n-1}(1-2\mu\lambda_k)\right)z_{n_0+1},
\qquad \norm{z_{n+1}}\leq\norm{z_n}.
\]
Because $\lambda_n\to\lambda^\star>0$, choose $M\geq {n_0+1}$ such
that $\lambda_n\geq\lambda^\star/2$ for every $n\geq M$.
For example, any $M\geq {n_0+1}$ satisfying
\[
C_\mu^H q^{(M-({n_0+1}))/2}\sqrt{\Psi(\theta_{n_0+1})}\leq\lambda^\star/2
\]
has this property. Indeed, with Proposition~\ref{cor::conv_Xgen}, for every $n\geq M$, since $0<q<1$,
\[
|\lambda_n-\lambda^\star|
\leq C_\mu^H q^{(n-({n_0+1}))/2}\sqrt{\Psi(\theta_{n_0+1})}
\leq C_\mu^H q^{(M-({n_0+1}))/2}\sqrt{\Psi(\theta_{n_0+1})}
\leq \lambda^\star/2.
\]
Consequently,
\[
\lambda_n
\geq \lambda^\star-|\lambda_n-\lambda^\star|
\geq \lambda^\star/2.
\]
Such an index $M$ exists because $q\in(0,1)$.

Taking limits in~\eqref{eq::rank_parameter_bound} gives
$\mu\lambda^\star\leq1/2$, so $\gamma\in(0,1)$, and for $n\geq M$,
\[ 
0<1-2\mu\lambda_n\leq1-\mu\lambda^\star=\gamma
\]
and $$\norm{z_n}\leq\gamma^{n-M}\norm{z_M}. $$

  Since
$u_n-\theta^\star\in H$ and $z_n\in H^\perp$, with  \eqref{eq::rank_range_rates}, we have
\[
\norm{\theta_n-\theta^\star}^2
=\norm{u_n-\theta^\star}^2+\norm{z_n}^2 \leq   q^{n-({n_0+1})}\Psi(\theta_{{n_0+1}})+\gamma^{2(n-M)}\norm{z_M}^2.
\]

\end{proof}

\subsection{Extension to Generic Invertible $R$}

\label{sec::invertible_R}

In this section $X^{\top}X$ has full rank, $\cR(\theta)=\norm{R\theta}^2$  and $R\in\R^{d\times d}$
is invertible. We additionally set
\[
m_R:=\lambda_{\min}(R^{\top}R)>0,\qquad
M_R:=\lambda_{\max}(R^{\top}R),\qquad \kappa_R:=M_R/m_R.
\]

We start with an adapted version of Lemma~\ref{lem::useful_boundary}
\begin{lemma}
\label{lem::R_optimal}
For $\lambda\geq0$, the regularized minimizer is
\[
\theta_\lambda^\star=(X^{\top}X+\lambda R^{\top}R)^{-1}X^{\top}y.
\]
There exists a unique $\lambda^\star>0$ such that
$\cL_X(\theta_{\lambda^\star}^\star)-\cL^\star=\eta$.
The vector $\theta^\star:=\theta_{\lambda^\star}^\star$ is the
unique minimizer of $\cR$ on $\etalevelset$, and satisfies
\[
v(\theta^\star)=-\lambda^\star R^{\top}R\theta^\star.
\]
For every $\theta\in\partial \etalevelset$, with $\delta\theta=\theta-\theta^\star$,
\begin{equation}\label{eq::R_boundary_identity}
\Phi(\theta):=\norm{R\theta}^2-\norm{R\theta^\star}^2
=\norm{R\delta\theta}^2+
  \frac{\norm{X\delta\theta}^2}{\lambda^\star}.
\end{equation}
In particular, with $K_R:=M_R+S/\lambda^\star$,
\[
m_R\norm{\delta\theta}^2\leq\Phi(\theta)
\leq K_R\norm{\delta\theta}^2.
\]
\end{lemma}
\begin{proof}
Set $w=R\theta$ and $\widetilde X=XR^{-1}$.
The regularized objective becomes
\[
\|\widetilde Xw-y\|^2+\lambda\|w\|^2.
\]
The matrix $\widetilde X$ has full column rank,
the minimum loss is unchanged, and
\[
\|\widetilde X R\theta_0^\star\|^2
=\|X\theta_0^\star\|^2=P.
\]

Proposition~\ref{prop:equivalence} and the convex reformulation
therefore give existence, uniqueness, and the minimum-regularizer
characterization. The normal equations give the stated closed
form and KKT relation.
We now prove the identity for $\Phi$. For $\theta\in\partial \etalevelset$,
write $\delta\theta=\theta-\theta^\star$. Expanding the squared
norm in the definition of $\Phi$ gives
\begin{align*}
\Phi(\theta)
&=\norm{R(\theta^\star+\delta\theta)}^2
  -\norm{R\theta^\star}^2=\norm{R\delta\theta}^2
  +2\langle R\theta^\star,R\delta\theta\rangle=\norm{R\delta\theta}^2
  +2\langle R^{\top}R\theta^\star,\delta\theta\rangle.
\end{align*}

Since both $\theta$ and $\theta^\star$ belong to $\partial \etalevelset$,
we have $\cL_X(\theta)=\cL_X(\theta^\star)=\cL^\star+\eta$.
and
\begin{align*}
0
&=\cL_X(\theta)-\cL_X(\theta^\star)=\norm{X\theta^\star-y+X\delta\theta}^2
  -\norm{X\theta^\star-y}^2=\norm{X\delta\theta}^2
  +2\langle X\theta^\star-y,X\delta\theta\rangle=\norm{X\delta\theta}^2
  +2\langle v(\theta^\star),\delta\theta\rangle.
\end{align*}

Using the KKT condition for the regularized loss
at $\theta^\star$,  we have $0=\nabla\cL_X^{\lambda^\star}(\theta^\star)
 =2v(\theta^\star)+2\lambda^\star R^{\top}R\theta^\star$.
Substituting $v(\theta^\star)=-\lambda^\star R^{\top}R\theta^\star$
into the preceding identity, and using $\lambda^\star>0$,
gives
\begin{equation}\label{eq::R_boundary_cross_term}
2\langle R^{\top}R\theta^\star,\delta\theta\rangle
=\frac{\norm{X\delta\theta}^2}{\lambda^\star}.
\end{equation}
Inserting this equality into the expansion of $\Phi$ proves
\eqref{eq::R_boundary_identity}.
Finally, by the definitions of $m_R$, $M_R$, and $S$,
\[
m_R\norm{\delta\theta}^2
\leq\norm{R\delta\theta}^2
\leq M_R\norm{\delta\theta}^2,
\qquad
\norm{X\delta\theta}^2\leq S\norm{\delta\theta}^2.
\]
The nonnegativity of $\norm{X\delta\theta}^2/\lambda^\star$
and these bounds yield
\[
m_R\norm{\delta\theta}^2\leq\Phi(\theta)
\leq\left(M_R+\frac{S}{\lambda^\star}\right)
       \norm{\delta\theta}^2
=K_R\norm{\delta\theta}^2.
\]
\end{proof}

The main difference with $R^{\top}R = I_d$ is that we have a looser bound on $\lambda_n$, which makes us add a hypothesis on $\eta$ in the convergence result.

\begin{lemma}[Stability in $E_\eta$, bound on $\lambda_n$, generic $R$]
\label{lem::R_original_bound}
Suppose Assumption~\ref{ass:problem} is verified. Suppose $0<\mu\leq1/(4S)$. Then $n_0:=\inf\{n\geq 0:\theta_n\in E_\eta\}$ is finite.
For every $n\geq n_0+1$, $\theta_n\in\partial \etalevelset$,
$\lambda_n>0$, and
\begin{equation}\label{eq::R_lambda_bound}
\mu\lambda_n M_R
\leq\frac{\kappa_R\sqrt\eta}{\sqrt P-\sqrt\eta}
       \left(\sqrt{S/s}+\mu S\right).
\end{equation}
\end{lemma}
\begin{proof}
Before entry the iteration is ordinary gradient descent, so the
argument in Section~\ref{sec:proof_main_thm} applies. For $\theta\in E_\eta$,
the unregularized gradient step remains in $E_\eta$. Also $0\notin E_\eta$,
and full column rank of $X$ and invertibility of $R^{\top}R$ imply
$\norm{XR^{\top}R\theta}>0$. Consequently $g_n(\lambda)$ has a strictly positive
quadratic coefficient and $g_n(0)\leq -4 \mu s(1 - \mu s) \eta <0$, so it admits a unique strictly positive root
and the next iterate belongs to $\partial E_\eta$. We deduce that for $n\geq {n_0+1}$, $\theta_n\in \partial E_\eta$.

We have, Lemma~\ref{lem::boundedR},
\[
\norm{\theta_n-\theta_{n+1}}\leq \norm{\theta_n- \theta^\star_0} + \norm{\theta_{n+1}-\theta^\star_0} \leq 2\sqrt{\eta/s}.
\]
Using the same argument as in Lemma~\ref{lem::boundedR},
\[
\norm{R^{\top}R\theta_n}\geq m_R\norm{\theta_n}
\geq\frac{m_R}{\sqrt S}(\sqrt P-\sqrt\eta).
\]
Using $\lambda_n R^{\top}R\theta_n=h_n-v_n$ and the fact that $\norm{v_n}\leq\sqrt{S\eta}$  and
$h_n=(\theta_n-\theta_{n+1})/(2\mu)$, we have 
\[
\mu\lambda_n\norm{R^{\top}R\theta_n} \leq \mu \|h_n\| + \mu\|v_n\|
\leq\sqrt{\eta/s}+\mu\sqrt{S\eta}.
\]
The preceding lower bound proves~\eqref{eq::R_lambda_bound}.
\end{proof}

\begin{theorem}[Geometric convergence generic $R$]
\label{thm::R_original}
Suppose Assumption~\ref{ass:problem} is verified. Suppose $0<\mu\leq\frac1{4S}$ and
\begin{equation}\label{eq::R_original_condition}
\eta\leq
\frac{P}{\left[1+2\kappa_R\left(\sqrt{S/s}+\mu S\right)\right]^2}
\end{equation}
Set
$
q:=1- \mu s
$.
Then, for every $n\geq {n_0+1}$,
\[
\Phi(\theta_{n})\leq q^{n-({n_0+1})}\Phi(\theta_{{n_0+1}}),\qquad
\norm{\theta_n-\theta^\star}
\leq q^{(n-({n_0+1}))/2}\sqrt{\Phi(\theta_{{n_0+1}})/m_R}.
\]
Furthermore, setting
\[
D_\mu:=\frac{1}{m_R\sqrt{\rho_-}\sqrt{m_R}}
 \left(\frac{1+\sqrt{q}}{2\mu}+S+\lambda^\star M_R\right),
\]
one has
\[
|\lambda_n-\lambda^\star|
\leq D_\mu q^{(n-({n_0+1}))/2}\sqrt{\Phi(\theta_{{n_0+1}})}.
\]
Thus both iterates and parameters converge geometrically.

\end{theorem}
\begin{proof}
First note that, since \(0<\eta<P\),  the  hypothesis on \(\eta\) implies
\[
\left[1+2\kappa_R\left(\sqrt{S/s}+\mu S\right)\right]\sqrt{\eta}\leq\sqrt P
\]
which in turn implies 
 
\begin{equation} \label{eq::R_original_condition2}
\frac{\kappa_R\sqrt{\eta}}{\sqrt P-\sqrt{\eta}}
\left(\sqrt{S/s}+\mu S\right)\leq\frac12.
\end{equation}

Following the same arguments as in the case $R=I_d$ (see~\eqref{eq:argument1}) and the fact that $\theta_n,\theta_{n+1} \in \partial \etalevelset$, we have
\[
\langle v_n,h_n\rangle=\mu\norm{Xh_n}^2,\qquad
\Phi(\theta_{n})-\Phi(\theta_{n+1})
=4\mu\langle R^{\top}R\theta_n,h_n\rangle-4\mu^2\norm{Rh_n}^2.
\]
Multiplying the second identity by $\lambda_n$, and using
$\lambda_n R^{\top}R\theta_n=h_n-v_n$, gives
\begin{align*}
\lambda_n(\Phi(\theta_n)-\Phi(\theta_{n+1}))
&=4\mu\langle h_n-v_n,h_n\rangle
  -4\mu^2\lambda_n\norm{Rh_n}^2\\
&=4\mu\left(\norm{h_n}^2-\langle v_n,h_n\rangle
                     -\mu\lambda_n\norm{Rh_n}^2\right).
\end{align*}

Substituting
$\langle v_n,h_n\rangle=\mu\norm{Xh_n}^2$, we obtain
\[
\lambda_n(\Phi(\theta_n)-\Phi(\theta_{n+1}))
=4\mu\left(\norm{h_n}^2-\mu\norm{Xh_n}^2
                     -\mu\lambda_n\norm{Rh_n}^2\right).
\]

To bound this expression, we use the fact that  $\mu S\leq1/4$, 
$
\norm{Xh_n}^2\leq S\norm{h_n}^2$ and $
\norm{Rh_n}^2\leq M_R\norm{h_n}^2.
$ Lemma~\ref{lem::R_original_bound} and
\eqref{eq::R_original_condition2} give
$\mu\lambda_n M_R\leq1/2$.
Consequently,
\begin{align*}
\lambda_n(\Phi(\theta_n)-\Phi(\theta_{n+1}))
&\geq4\mu(1-\mu S-\mu\lambda_n M_R)\norm{h_n}^2\\
&\geq4\mu\left(1-\frac14-\frac12\right)\norm{h_n}^2
=\mu\norm{h_n}^2.
\end{align*}
Since $\lambda_n>0$ on $E_\eta$, we may divide by $\lambda_n$:
\begin{equation}\label{eq::R_lyapunov_decrease}
\Phi(\theta_n)-\Phi(\theta_{n+1})\geq\frac{\mu}{\lambda_n}\norm{h_n}^2.
\end{equation}

We now establish a lower bound on
$\|h_n\|^2/\lambda_n$ in terms of $\Phi(\theta_n)$.

The  identity~\eqref{eq::R_boundary_cross_term}, proved
in Lemma~\ref{lem::R_optimal}, gives
\[
2\lambda^\star
\langle R^\top R\theta^\star,\delta \theta_n\rangle
=\|X\delta \theta_n\|^2.
\]
Using the definition of $h_n$ and the KKT condition
at $\theta^\star$, we obtain
\begin{align*}
\langle h_n,\delta \theta_n\rangle
&=\|X\delta \theta_n\|^2
  +\lambda_n\|R\delta \theta_n\|^2\\
&\quad+(\lambda_n-\lambda^\star)
  \langle R^\top R\theta^\star,\delta \theta_n\rangle\\
&=\frac{1}{2}\|X\delta \theta_n\|^2
  +\lambda_n\left(
  \|R\delta \theta_n\|^2
  +\frac{\|X\delta \theta_n\|^2}{2\lambda^\star}
  \right).
\end{align*}

Assume first that $\delta \theta_n\neq 0$.
By the Cauchy--Schwarz inequality and the inequality
$(a+b)^2\geq 4ab$, we deduce that
\begin{align*}
\frac{\|h_n\|^2}{\lambda_n}
&\geq
\frac{\langle h_n,\delta \theta_n\rangle^2}
     {\lambda_n\|\delta \theta_n\|^2}\\
&\geq
\frac{\|X\delta \theta_n\|^2}{\|\delta \theta_n\|^2}
\left(
2\|R\delta \theta_n\|^2
+\frac{\|X\delta \theta_n\|^2}{\lambda^\star}
\right)\\
&\geq
s\left(
\|R\delta \theta_n\|^2
+\frac{\|X\delta \theta_n\|^2}{\lambda^\star}
\right)\\
&=s\Phi(\theta_n),
\end{align*}
where the last equality follows from the exact
expression of $\Phi$ on $\partial E_\eta$.
The same inequality trivially holds if $\delta \theta_n=0$.

Combining this estimate with~\eqref{eq::R_lyapunov_decrease},
we obtain
\[
\Phi(\theta_{n+1})
\leq (1-\mu s)\Phi(\theta_n).
\]

Setting $q:=1-\mu s\in(0,1)$, we conclude that,
for every $n\geq n_0+1$,
\[
\Phi(\theta_n)
\leq q^{n-n_0-1}\Phi(\theta_{n_0+1}).
\]

By Lemma~\ref{lem::R_optimal}, we have
\[
m_R\|\theta_n-\theta^\star\|^2
\leq \Phi(\theta_n).
\]
Consequently,
\[
\|\theta_n-\theta^\star\|
\leq
q^{(n-n_0-1)/2}
\sqrt{\frac{\Phi(\theta_{n_0+1})}{m_R}}.
\]

It remains to establish the convergence of
$\lambda_n$ to $\lambda^\star$.
With $\delta \theta_n=\theta_n-\theta^\star$, the KKT condition at $\theta^\star$ gives
\[
h_n=(X^{\top}X+\lambda^\star R^{\top}R)\delta \theta_n
       +(\lambda_n-\lambda^\star)R^{\top}R\theta_n
    =\frac{\delta \theta_n-\delta \theta_{n+1}}{2\mu}.
\]
Hence,
\begin{align*}
|\lambda_n-\lambda^\star|
\|R^\top R\theta_n\|
&\leq
\|h_n\|+(S+\lambda^\star M_R)\|\delta \theta_n\|\leq
\frac{\|\delta \theta_n\|+\|\delta \theta_{n+1}\|}{2\mu}
+(S+\lambda^\star M_R)\|\delta \theta_n\|.
\end{align*}

Moreover, by Lemma~\ref{lem::R_optimal} and the contraction inequality,
\[
\|\delta \theta_n\|
\leq \sqrt{\frac{\Phi(\theta_n)}{m_R}},
\]
and
\[
\|\delta \theta_{n+1}\|
\leq \sqrt{\frac{\Phi(\theta_{n+1})}{m_R}}
\leq \sqrt{q}
\sqrt{\frac{\Phi(\theta_n)}{m_R}}.
\]

Since $\theta_n\in E_\eta$, we also have (from the proof of Lemma~\ref{lem::boundedR})
\[
\|R^\top R\theta_n\|
\geq m_R\|\theta_n\|
\geq m_R\sqrt{\rho_-}>0.
\]

Combining these inequalities yields
\[
|\lambda_n-\lambda^\star|
\leq D_\mu\sqrt{\Phi(\theta_n)},
\]
where
\[
D_\mu:=
\frac{1}{m_R\sqrt{\rho_-}\sqrt{m_R}}
\left(
\frac{1+\sqrt{q}}{2\mu}
+S+\lambda^\star M_R
\right).
\]

Finally, using the geometric decay of $\Phi(\theta_n)$,
we obtain
\[
|\lambda_n-\lambda^\star|
\leq
D_\mu q^{(n-n_0-1)/2}
\sqrt{\Phi(\theta_{n_0+1})}.
\]
This concludes the proof.

\end{proof}

\begin{remark}
Set $\kappa_X=S/s$. Provided that
\[
\eta\leq
\frac{P}{
\left[1+2\kappa_R
\left(\sqrt{\kappa_X}+\frac14\right)\right]^2},
\]
we may choose $\mu=1/(4S)$ in the previous theorem.
The resulting convergence factor is
\[
q=1-\frac{1}{4\kappa_X}.
\]
This is comparable to the classical convergence rate
of gradient descent for strongly convex quadratic
loss functions. Thus, under the stated assumptions,
the simultaneous estimation of the regularization
parameter does not deteriorate the order of the
iteration complexity in terms of $\kappa_X$ after entering $\etalevelset$.
\end{remark}

\begin{remark}
The condition on $\eta$ is stronger than $\eta<P$
and depends on the conditioning of both $R$ and $X$.
It guarantees the convergence of our algorithm for
sufficiently small values of $\eta$.

There is also an interplay between the conditions
on $\mu$ and $\eta$. The stronger condition
\[
\eta\leq
\frac{P}{
\left[1+2\kappa_R
\left(\sqrt{\kappa_X}+\frac14\right)\right]^2}
\]
ensures that the previous theorem applies for every
$0<\mu\leq 1/(4S)$.

An open question is whether the convergence result
can be extended to the whole range $0<\eta<P$,
possibly at the expense of a more restrictive
step-size condition.
\end{remark}

\section{The Interpolation Step}\label{app:algorithms}
Below in Algorithm~\ref{alg:interpolation} we detail the step $\textsc{Interpolation}(\lambda_{\mathrm{root}})$ that is used in Algorithm~\ref{alg:method} to handle non-quadratic functions. 
It is only called when $g_n(\lambda_{\mathrm{root}})>0$, with $g_n$ defined in \eqref{eq:gn}, which never happens for quadratic losses. 
Since $g_n(0)=-c_n \le 0$, it refines an interval $[\lambda_-,\lambda_+]$ with $g_n(\lambda_-)\le0<g_n(\lambda_+)$, starting from $[0,\lambda_{\mathrm{root}}]$, and returns $\lambda_-$, so that $\theta_{n+1}$ always lies in $\etalevelset$. 
Here $\lambda_{\mathrm{root}}$ is the largest root of the model \eqref{eq:model}, and the $\lambda$ we look for is the root of $g_n$. When $\cL$ is convex in the direction $d_n$, $g_n$ has a single root in $[0,\lambda_{\mathrm{root}})$, which is the largest feasible $\lambda$. Since the root of $g_n$ always lies in $(\lambda_-,\lambda_+]$, stopping when $\lambda_+-\lambda_-\le\varepsilon=2^{-10}\lambda_{\mathrm{root}}$ (\textit{i.e.} when we have shrunk the size of the interval by $2^{10}$) guarantees that the returned $\lambda_-$ is at most $\varepsilon$ below the true $\lambda$.

The first trial for the true $\lambda$ is the largest root of \eqref{eq:model} with $a_n$ replaced by $\tilde a_n=a_n+g_n(\lambda_{\mathrm{root}})/\lambda_{\mathrm{root}}^2$ (see Section~\ref{sec:nonquadratic}). 
It needs no additional gradient or Hessian-vector product, since $g_n(0)=-c_n$, $g_n'(0)=b_n$ and $g_n(\lambda_{\mathrm{root}})$ are already computed at that stage. 
Whether it is feasible or not, it replaces either $\lambda_-$ or $\lambda_+$, respectively. We then do secant steps until $\lambda_+-\lambda_-\le\varepsilon$.
The next trial is the zero of the straight line joining the points $(\lambda_-,g_n(\lambda_-))$ and $(\lambda_+,g_n(\lambda_+))$ of the graph of $g_n$, that is
\begin{equation*}
\lambda=\lambda_--g_n(\lambda_-)\,\frac{\lambda_+-\lambda_-}{g_n(\lambda_+)-g_n(\lambda_-)}.
\end{equation*}
If $g_n(\lambda)\le0$, this trial becomes the new $\lambda_-$, otherwise it becomes the new $\lambda_+$, so that the root of $g_n$ stays in $[\lambda_-,\lambda_+]$. This is a bisection where the midpoint is replaced by a guess that uses the values of $g_n$, not only their signs. 
Since a convex $g_n$ lies below this line, the trial always lands on the feasible side. Only $\lambda_-$ moves and the interval never becomes shorter than $\lambda_+$ minus the root of $g_n$, so our stopping criterion would fail. 
The Illinois modification \cite{dowell1971modified} fixes this. When the same end ($\lambda_-$ in this case) has been replaced twice in a row, the value of $g_n$ stored at the other end is halved ($g_n(\lambda_+)$ is replaced by $g_n(\lambda_+)/2$). 
This moves the next value tried towards that end, so that it soon lands on the infeasible side and $\lambda_+$ moves too. Each trial is kept at distance at least $\varepsilon/2$ from both ends, so that the interval shrinks at every evaluation of $\cL$, and the last evaluation certifies that $\lambda_-$ is within $\varepsilon$ of the root of $g_n$.

\begin{algorithm}[H]
	\caption{$\textsc{Interpolation}(\lambda_{\mathrm{root}})$, called when $g_n(\lambda_{\mathrm{root}})>0$}\label{alg:interpolation}
	\begin{algorithmic}[1]
		\Require $a_n$, $b_n$, $c_n$ from \eqref{eq:model}, $\lambda_{\mathrm{root}}$, $g_n(\lambda_{\mathrm{root}})$, tolerance $\varepsilon=2^{-10}\lambda_{\mathrm{root}}$
		\State $(\lambda_-,g_-)\gets(0,-c_n)$, \ $(\lambda_+,g_+)\gets(\lambda_{\mathrm{root}},g_n(\lambda_{\mathrm{root}}))$
		\State $\tilde a_n\gets a_n+g_+/\lambda_{\mathrm{root}}^2$ \Comment{corrected curvature, Section~\ref{sec:nonquadratic}}
		\State $\lambda\gets\bigl(-b_n+\sqrt{b_n^2+4\tilde a_nc_n}\bigr)/(2\tilde a_n)$ \Comment{first trial}
		\While{$\lambda_+-\lambda_->\varepsilon$}
		\State $\lambda\gets\min\{\max\{\lambda,\lambda_-+\varepsilon/2\},\lambda_+-\varepsilon/2\}$ \Comment{strictly inside the bracket}
		\State $g\gets g_n(\lambda)$ \Comment{one evaluation of $\cL$}
		\If{$g\le0$}
		\State if $\lambda_-$ was also replaced at the previous step, $g_+\gets g_+/2$ \Comment{Illinois}
		\State $(\lambda_-,g_-)\gets(\lambda,g)$
		\Else
		\State if $\lambda_+$ was also replaced at the previous step, $g_-\gets g_-/2$ \Comment{Illinois}
		\State $(\lambda_+,g_+)\gets(\lambda,g)$
		\EndIf
		\State $\lambda\gets\lambda_--g_-\,(\lambda_+-\lambda_-)/(g_+-g_-)$ \Comment{secant step}
		\EndWhile
		\State \Return $\lambda_-$
	\end{algorithmic}
\end{algorithm}

\paragraph{Benefit of our approach}Table~\ref{tab:ablation} compares, on the same runs, three ways of selecting $\lambda_n$. The first two compute $\lambda_{\mathrm{root}}$ from the second-order Taylor expansion \eqref{eq:model}, as in Algorithm~\ref{alg:method}, and then use either Algorithm~\ref{alg:interpolation} or ten halvings of $[0,\lambda_{\mathrm{root}}]$ (a bisection, which reaches the same tolerance). The third is a direct root-finding on $g_n$ that does not use \eqref{eq:model}. The latter starts from $\lambda_{n-1}$, doubles or halves $\lambda$ until it brackets the root of $g_n$, then performs ten bisection steps. 
The number of evaluations of $\cL$ per iteration includes the test to check if $\theta_n\in\etalevelset$ and, for the first two methods, the evaluations at $\tilde\theta_n$ and at $\tilde\theta_n+\lambda_{\mathrm{root}}d_n$. 
The cost per iteration is the number of evaluations of $\cL$, each gradient counts as two evaluations of $\cL$, and  Hessian-vector products count as four. These are typical ratios for derivatives computed with automatic differentiation. 
Since  every method evaluates $\cL$ and $\nabla\cL$ at $\theta_n$, these two are not counted. When $\lambda_{\mathrm{root}}$ is feasible, neither Algorithm~\ref{alg:interpolation} nor the bisection is called and the first two methods coincide. This is always the case on quadratic losses, where \eqref{eq:model} is exact, and almost always on the two factorized models. Elsewhere, the interpolation needs two to three times fewer evaluations of $\cL$ than the bisection. Despite the gradient and the Hessian-vector product it requires, Algorithm~\ref{alg:method} with interpolation (detailed in Algorithm~\ref{alg:interpolation}) is the cheapest method on every problem, with a final error on $\lambda$ smaller than or comparable to that of the direct root-finding.
\begin{table}[H]\centering\small
\caption{Three ways of selecting $\lambda_n$, the Taylor expansion~\eqref{eq:model} followed by Algorithm~\ref{alg:interpolation} (ours) or by a bisection, and a direct root-finding on $g_n$: evaluations of $\cL$ and cost per iteration (defined in the text), and final error $|\lambda_N/\lambda^\star-1|$, median over five seeds. Bold: the cheapest method.}
\label{tab:ablation}
\begin{tabular}{llrrrrrrrrr}
\toprule
 & & \multicolumn{3}{c}{Taylor + Algorithm~\ref{alg:interpolation}} & \multicolumn{3}{c}{Taylor + bisection} & \multicolumn{3}{c}{direct root-finding} \\
\cmidrule(lr){3-5}\cmidrule(lr){6-8}\cmidrule(lr){9-11}
problem & quadratic $\cL$ & $\cL$ evals & cost & error & $\cL$ evals & cost & error & $\cL$ evals & cost & error \\
\midrule
ridge (noisy) & yes & 2.9 & \textbf{7.7} & 3e-09 & 2.9 & \textbf{7.7} & 3e-09 & 14.6 & 13.6 & 1e-04 \\
ridge (spectrum) & yes & 2.8 & \textbf{7.1} & 5e-05 & 2.8 & \textbf{7.1} & 5e-05 & 13.4 & 12.4 & 4e-04 \\
deconvolution & yes & 3.0 & \textbf{7.9} & 8e-11 & 3.0 & \textbf{7.9} & 8e-11 & 14.9 & 13.9 & 2e-04 \\
quartic & no & 3.4 & \textbf{7.1} & 6e-05 & 10.5 & 14.2 & 3e-05 & 12.1 & 11.1 & 3e-04 \\
logistic & no & 3.9 & \textbf{8.7} & 3e-07 & 12.6 & 17.4 & 1e-04 & 14.7 & 13.7 & 2e-04 \\
random features & no & 4.9 & \textbf{9.8} & 1e-07 & 12.8 & 17.7 & 7e-05 & 14.8 & 13.8 & 9e-06 \\
deep linear & no & 2.9 & \textbf{7.5} & 8e-04 & 2.9 & \textbf{7.5} & 8e-04 & 14.2 & 13.2 & 3e-04 \\
diagonal network & no & 2.9 & \textbf{7.6} & 2e-02 & 2.9 & \textbf{7.6} & 2e-02 & 14.3 & 13.3 & 2e-02 \\
\bottomrule
\end{tabular}

\end{table}

Two cases are not covered by Algorithm~\ref{alg:method}. If $a_n\le0$ we set $\lambda_n=0$ (Section~\ref{sec:quadratic}). If $\tilde\theta_n\notin\etalevelset$, \textit{i.e.} $c_n<0$, the model may not have a real root, so we also set $\lambda_n=0$. The step size of the second phase is chosen so that the iterates do not leave $\etalevelset$ after entering it (Appendix~\ref{app:reproducibility}).

\section{Experimental Details and Additional Results}\label{app:experiments}
We first give additional details on the problems considered throughout the paper and then provide additional experiments and figures that did not fit in the main text.

\subsection{Description of the Problems Considered}\label{app:problems}
Before describing each problem in detail, Table~\ref{tab:problems} summarizes all those used in Figures~\ref{fig:quadratics} and~\ref{fig:nonquadratic} and Appendix~\ref{app:deblurring} hereafter. 
When the problem has a validation set, $\eta$ is given by the validation rule prescribed in Section~\ref{sec:eta}. 
On the inverse problems it is given by the noise level (Morozov's principle). 
When no a priori way to set $\eta$ is available (typically on synthetic or toy problems), we take $\eta = 10^{-4}(\cL(\theta_0)-\cL^\star)$, \textit{i.e.}, reducing the initial sub-optimality $10^4$ times.
\begin{table}[H]\centering\small
\caption{Problems of Sections~\ref{sec:quadratic-exp}, \ref{sec:nonquadratic-exp} and~\ref{sec:weightdecay}. The grokking problems are described in Appendix~\ref{app:grokking}. $N$ is the total number of iterations used.}
\label{tab:problems}
\begin{tabular}{@{}ll>{\raggedright\arraybackslash}p{3.3cm}>{\raggedright\arraybackslash}p{3.8cm}lr@{}}
\toprule
problem & loss & prediction & data & $\eta$ & $N$ \\
\midrule
synthetic quadratic & squared & $X\theta$ & $X\in\R^{200\times200}$, ill-conditioned, no noise & $10^{-4}(\cL(\theta_0)-\cL^\star)$ & $1000$ \\
ridge (noisy) & squared & $X\theta$ & $X\in\R^{250\times200}$, noisy targets & validation & $300$ \\
ridge (spectrum) & squared & $X\theta$ & $X\in\R^{250\times200}$, covariance spectrum $\propto i^{-2}$ & validation & $5000$ \\
deconvolution & squared & $X\theta$, $X$ a 1D Gaussian blur & $d=m=256$, $2\%$ noise & noise level & $4000$ \\
deblurring & squared & $X\theta$, $X$ a 2D Gaussian blur & $256\times256$ image & noise level & $4000$ \\
quartic & squared $+$ quartic & $X\theta$ & $X\in\R^{60\times50}$, no noise & $10^{-4}(\cL(\theta_0)-\cL^\star)$ & $2000$ \\
logistic & logistic $+\frac{1}{2m}\|\theta\|^2$ & $X\theta$ & $X\in\R^{500\times50}$, separable & $10^{-4}(\cL(\theta_0)-\cL^\star)$ & $200$ \\
random features & logistic & $\theta^\top\phi(x)$, $1000$ fixed ReLU features & MNIST, even vs odd, $500$ images & validation & $1000$ \\
deep linear & squared & $UVx$, $V\in\R^{8\times200}$ & $X\in\R^{250\times200}$, noisy targets & validation & $600$ \\
deep linear CIFAR & squared & $UVx$, $V\in\R^{8\times512}$ & CIFAR-10 cat vs dog, pretrained ResNet-18 features, $500\times512$ & validation & $1000$ \\
diagonal network & squared & $x^\top(U\odot V)$ & $X\in\R^{100\times200}$, $5$-sparse target & validation & $6000$ \\
\bottomrule
\end{tabular}
\end{table}

On the learning tasks $\cL$ is the mean of the loss over the $m$ training samples, on the inverse problems it is the sum $\|X\theta-y\|^2$. 
Unless stated otherwise (so mostly for synthetic problems), the ground truth $\theta_{\mathrm{true}}$ has i.i.d.\ standard Gaussian entries, when there is noise it is sampled from a Gaussian distribution, and the validation criterion is the mean squared error on $4000$ new samples with noiseless targets.

\paragraph{Synthetic problems} The synthetic quadratic is least squares with a square $X\in\R^{200\times200}$ with i.i.d.\ standard Gaussian entries, hence badly conditioned, and noiseless targets $y=X\theta_{\mathrm{true}}$, so that $\cL^\star=0$. 
The quartic problem is built similarly but adds a quartic term to the squared residuals, $\cL(\theta)=\frac1m\sum_i\bigl(r_i^2+0.05\,r_i^4\bigr)$ with $r=X\theta-y$, $X\in\R^{60\times50}$ with entries of variance $1/60$ and noiseless targets. Its curvature grows with the residuals, so $\cL$ does not have globally Lipschitz gradient and the second-order model of Section~\ref{sec:nonquadratic} is not exact. 
The logistic problem uses $m=500$ samples $x_i\in\R^{50}$ with entries of variance $1/50$ and labels $\mathrm{sign}(x_i^\top\theta_{\mathrm{true}})$. These data are separable, so $\cL$ includes the fixed term $\frac{1}{2m}\|\theta\|^2$ that makes it strongly convex, and $\cL^\star$ is estimated by running GD for many iterations. 
On these problems we initialize $\theta_0$ with i.i.d.\ $\mathcal{N}(0,9)$ entries and $\eta=10^{-4}(\cL(\theta_0)-\cL^\star)$, as there is no natural choice for $\eta$.

\begin{figure}[H]\centering
\subpanel{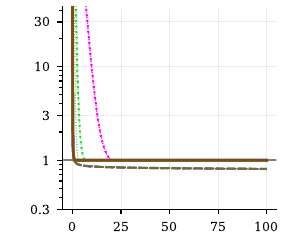}{$(\cL(\theta_n)-\cL^\star)/\eta$}{iteration (\% of $N$)}\hfill\subpanel{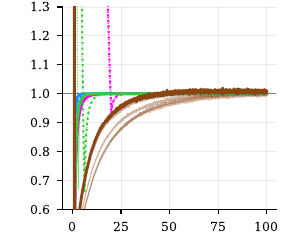}{$\lambda_n/\lambda^\star$}{iteration (\% of $N$)}\hfill\subpanel{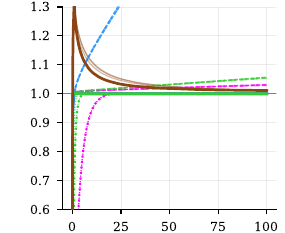}{$\|R\theta_n\|/\|R\theta^\star_{\lambda^\star}\|$}{iteration (\% of $N$)}\hfill\subpanel{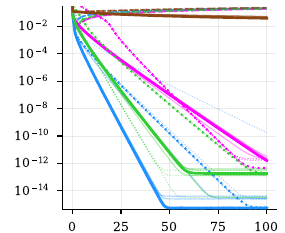}{$\|\theta_n-\theta^\star_{\lambda^\star}\|/\|\theta_0-\theta^\star_{\lambda^\star}\|$}{iteration (\% of $N$)}\\[4pt]
\includegraphics[scale=0.8]{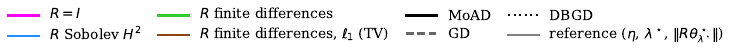}
\caption{Deblurring experiment of a $256\times256$ image with four different regularization penalties (one per color). Thin and bold lines have the same meaning as in Figure~\ref{fig:quadratics}.}
\label{fig:general}
\end{figure}

\paragraph{Inverse problems} On deconvolution, $\theta_{\mathrm{true}}\in\R^{256}$ is a piecewise-smooth signal with two plateaus, a ramp, a narrow spike and a Gaussian bump, sampled at $256$ equally spaced points of $[0,1]$, and $X$ is the convolution with a Gaussian kernel of standard deviation $4/255$ (\textit{i.e.}, approximately four pixels), with rows normalized to sum to $1$. It is square and invertible but very badly conditioned, so $\cL^\star=0$ and $\theta^\star_0=X^{-1}y$ amplifies the noise. On deblurring, $\theta_{\mathrm{true}}$ is the $256\times256$ grey-level image \emph{butterfly} of the Set5 dataset \cite{bevilacqua2012low}, with values in $[0,1]$ ($d=m=65536$), seen as samples on a periodic grid of $[0,1)^2$, and $X$ is a periodic Gaussian blur of standard deviation $2/256$, so that $X$ and the penalties below are diagonal in the 2D Fourier basis.
We set $\eta=\sigma^2m$ where $\sigma$ is the standard deviation of the noise (Morozov's principle) and $\theta_0=0$. 
The four penalties of Figure~\ref{fig:general} below are $R=I$, a discrete Sobolev $H^2$ norm ($R^\top R$ multiplies the Fourier coefficient of frequency $k$ by $(1+|k|^2/k_0^2)^2$, where $k_0=256/(4\pi)$), periodic horizontal and vertical finite differences together with the mean of the image (which makes $R$ invertible), and the anisotropic total variation $\|R\theta\|_1$ with the same $R$. Each $R$ is scaled so that $\|R\|=1$. For the three quadratic penalties $\theta^\star_\lambda$ has a closed form in the Fourier basis, for total variation it is computed by ADMM.

\paragraph{Regression} On ridge (noisy), $X\in\R^{250\times200}$ has entries of variance $1/200$ and $y$ is $X\theta_{\mathrm{true}}$ plus a noise of standard deviation $0.5$. On ridge (spectrum), the rows of $X\in\R^{250\times200}$ are drawn from $\mathcal{N}(0,\Sigma)$ with $\Sigma=\mathrm{diag}(i^{-2})_{1\le i\le200}$, and the noise has half the standard deviation of $X\theta_{\mathrm{true}}$. GD fits the directions of small variance last, so it starts fitting the noise later than on ridge (noisy). On both we initialize at $\theta_0=0$.

\paragraph{Classification with random features} We keep the first $6000$ training images of MNIST, labeled $-1$ for even digits and $1$ for odd ones, drop the pixels that are constant on these images, and shift and scale each of the $p$ remaining pixels to mean $0$ and standard deviation $1$ over the $6000$ images. Each image $x\in\R^{p}$ is mapped to $1000$ features $\max(0,W^\top x)$, where $W\in\R^{p\times1000}$ is sampled once with i.i.d.\ $\mathcal{N}(0,1/p)$ entries and then fixed. Each feature is then shifted and scaled in the same way over the $6000$ images. Each image $x$ is thus represented by its features $\phi(x)\in\R^{1000}$, and the task is the linear classification of the images in this feature space, with $\cL(\theta)=\frac1m\sum_{i=1}^m\log\bigl(1+\exp(-y_i\theta^\top\phi(x_i))\bigr)$ on $m=500$ images and no additional term. The other $5500$ images form the validation set, with the same logistic loss as criterion. Since there are more features than images, the data are separable. We again initialize at $\theta_0=0$.

\paragraph{Factorized models} For the deep linear network we predict $UVx$ with $U\in\R^{1\times8}$ and $V\in\R^{8\times p}$ and $x$ is the input data. The parameter is thus $\theta=(U,V)$ and $\cL(\theta)=\frac1m\sum_{i=1}^m(UVx_i-y_i)^2$.
It is trained from $\theta_0$ with i.i.d.\ $\mathcal{N}(0,0.05^2)$ entries. In the problem called ``deep linear'', the data follow the distribution of ridge (noisy) ($p=200$, $d=1608$). 
For ``deep linear CIFAR'', the inputs are the $p=512$ features taken from an ImageNet-pretrained ResNet-18 (whose weights are frozen) on the cat and dog images of CIFAR-10 (labels $-1$ and $1$). As previously done for the ``random features'' problem, we standardized on $500$ training images, and $5000$ other images form the validation set ($d=4104$). 
There the data are fixed and the random seeds (see Appendix~\ref{app:reproducibility} below) only change $\theta_0$. 
The diagonal network predicts $x^\top(U\odot V)$ with $U,V\in\R^{200}$, so that $\theta=(U,V)$, $d=400$ and $\cL(\theta)=\frac1m\sum_{i=1}^m\bigl(x_i^\top(U\odot V)-y_i\bigr)^2$, with $X\in\R^{100\times200}$ with i.i.d.\ standard Gaussian entries, a $5$-sparse $w_{\mathrm{true}}$ with nonzero entries of variance $9$, noise of standard deviation $0.5$ and $\theta_0\approx0.1$ (entries $0.1+0.01\,\mathcal{N}(0,1)$). Since $\min\{\|U\|^2+\|V\|^2: U\odot V=w\}=2\|w\|_1$, weight decay on $(U,V)$ actually produces an $\ell_1$ penalty on $U\odot V$ (Section~\ref{sec:earlystopping}). Deep linear CIFAR ($512$ features for $500$ images) and the diagonal network ($200$ unknowns for $100$ samples) interpolate the data, so $\cL^\star=0$. On deep linear, $\cL^\star$ is the least-squares minimum.

\subsection{Seeds, Step Sizes and Costs}\label{app:reproducibility}
Every experiment is repeated over $5$ seeds that change the randomness in initialization, noise or data generation.
The step size $\mu$ is tuned on a grid and selected as the one that most decreased the training objective after $1/10$ of the total number of iterations (so $N/10$ iterations). 
It is shared by GD and the first phase of \algname{} since they coincide. We then lower $\mu$ for \algname{} at the start of the second phase only if $\lambda_n$ does not stabilize or the iterates leave $\etalevelset$. This is justified by the fact that our convergence theorem puts more restriction on $\mu$ in phase two (\textit{i.e.}, after entering $\etalevelset$).

 When $\lambda^\star$ and $\theta^\star$ have a closed form we use it, otherwise they are computed numerically. In both cases those computations are only used to plot the convergence curves, they are not needed by any algorithm. Figure~\ref{fig:quadratics} counts oracle calls, one per evaluation of $\cL$, of $\nabla\cL$ or of a Hessian-vector product, each costing one or two matrix-vector products on a quadratic loss. The cost in Table~\ref{tab:ablation} counts a gradient as two evaluations of $\cL$ and a Hessian-vector product as four.

\subsection{Results for the Deblurring Problems with General Regularization}\label{app:deblurring}
Below we provide the figure for the result on deblurring where $R$ is a standard regularization used in the literature (Sobolev, finite differences, etc.) as detailed in Appendix~\ref{app:problems}.

\subsection{Gain of Weight Decay over Early Stopping}\label{app:headroom}
In Section~\ref{sec:weightdecay} and in Figure~\ref{fig:headroom}, we state that WD improves generalization over early stopping and that \algname{} improves generalization when finely tuned WD works (but without tuning). For these experiments we ran GD with $\lambda=0$ and with each $\lambda$ of a grid ($19$ values evenly spaced on a logarithmic scale, then we refine the grid with $9$ more values around the best one), each run with its own step size properly tuned as in Appendix~\ref{app:reproducibility}. We stopped the runs at  the lowest validation loss they reached. 
In Table~\ref{tab:headroom} below we report the gain in validation loss that a finely tuned weight-decay parameter $\lambda$ brings on each problem relative to the validation loss obtained with $\lambda=0$ (pure early stopping without weight decay). For \algname{} we report, as in Figure~\ref{fig:headroom} (where gain is scaled w.r.t. early stopping for the sake of readability), the gain of the last iterate of a single pass, which is not stopped early, and the last value of $\lambda_n$.
\begin{table}[H]
\centering
\caption{Gain in validation loss over early stopping of the best $\lambda$ of a grid search and of \algname{} (mean $\pm$ standard error over five seeds), and median over the seeds of the best $\lambda$ and of the last $\lambda_n$ of \algname{}. These numbers complement Figure~\ref{fig:headroom}.}
\label{tab:headroom}
\begin{tabular}{lrrrr}
\toprule
& \multicolumn{2}{c}{gain over early stopping (\%)} & \multicolumn{2}{c}{$\lambda$ (median)} \\
\cmidrule(lr){2-3}\cmidrule(lr){4-5}
problem & best $\lambda$ & \algname{} & best $\lambda$ & \algname{} \\
\midrule
ridge (noisy) & $5.4$ $\pm$ 0.5 & $5.0$ $\pm$ 0.6 & $9.5\cdot 10^{-4}$ & $7.1\cdot 10^{-4}$ \\
random features & $3.2$ $\pm$ 0.4 & $3.1$ $\pm$ 0.4 & $4.2\cdot 10^{-2}$ & $4.7\cdot 10^{-2}$ \\
deep linear & $7.1$ $\pm$ 1.0 & $6.7$ $\pm$ 1.2 & $9.5\cdot 10^{-3}$ & $9.5\cdot 10^{-3}$ \\
diagonal network & $90.1$ $\pm$ 2.5 & $81.0$ $\pm$ 2.8 & $7.5\cdot 10^{-2}$ & $2.4\cdot 10^{-2}$ \\
\bottomrule
\end{tabular}

\end{table}

\subsection{Additional Details on the Grokking Experiments}\label{app:grokking}
For modular addition, the neural network has one hidden layer of width $256$, and we perform two experiments, one with quadratic and one with ReLU activations. 
	The network takes one-hot pairs $(a,b)$ with $a,b\in\{0,\dots,30\}$ and predicts $a+b \bmod 31$, with the squared loss on one-hot labels. 
	Half of the $961$ pairs are used for training and the other half for testing. 
	On MNIST, we use the MLP of \citet{liu2023omnigrok} which has three layers of width $200$ with ReLU activations and is trained on $1000$ images with the squared loss on one-hot labels, and tested on $10000$ images. 
	Its weights and biases are drawn from the default initialization of PyTorch (uniform on $[-1/\sqrt{n_{\mathrm{in}}},1/\sqrt{n_{\mathrm{in}}}]$, with $n_{\mathrm{in}}$ the input size of the layer) and then all multiplied by $3$. Such a large initial norm makes the network fit the training set long before it generalizes, which is how \citet{liu2023omnigrok} induce grokking on MNIST (they even multiply by $8$). 
	Each fixed $\lambda$ is selected on a grid as the fastest to generalize on the test set, which favors these baselines, since \algname{} does not use the test set. Table~\ref{tab:grokking} reports the values chosen and the latest value of $\lambda_n$ used by \algname{} (before finishing with GD).
\begin{table}[H]\centering\small
	\caption{Values of $\lambda$ in Figure~\ref{fig:grokking}, and range over five seeds of the value of $\lambda_n$ at which \algname{} switches to GD.}
	\label{tab:grokking}
	\begin{tabular}{lcccc}
		\toprule
		& too small & tuned & too large & \algname{} (settled $\lambda_n$) \\
		\midrule
		modular, quadratic & $2.1\times10^{-5}$ & $2.1\times10^{-3}$ & $6.3\times10^{-3}$ & $4.1$--$4.7\times10^{-3}$ \\
		modular, ReLU & $2.1\times10^{-5}$ & $2.1\times10^{-3}$ & $6.3\times10^{-3}$ & $3.7$--$5.7\times10^{-3}$ \\
		MNIST & $10^{-3}$ & $10^{-2}$ & $3\times10^{-2}$ & $0.8$--$1.4\times10^{-2}$ \\
		\bottomrule
	\end{tabular}
\end{table}
We finally report the training loss and training accuracy in Figure~\ref{fig:grokking-train} below. They show that the training accuracy reaches $100$\% very early, whereas progress on the test set can appear much later (Figure~\ref{fig:grokking}). This is exactly the grokking phenomenon. The figure also shows that a too large $\lambda$ can degrade not only the test but also the training performance.
\begin{figure}[H]\centering
	\begin{minipage}[t]{0.32\linewidth}\centering{\scriptsize Modular addition, quadratic}\\[2pt]\includegraphics[height=2.9cm,width=\linewidth,keepaspectratio]{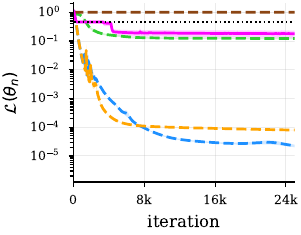}\\\includegraphics[height=2.9cm,width=\linewidth,keepaspectratio]{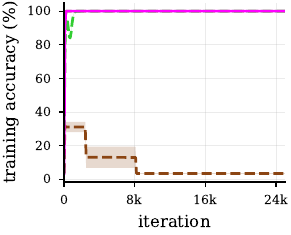}\end{minipage}\hfill
	\begin{minipage}[t]{0.32\linewidth}\centering{\scriptsize Modular addition, ReLU}\\[2pt]\includegraphics[height=2.9cm,width=\linewidth,keepaspectratio]{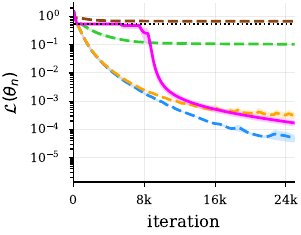}\\\includegraphics[height=2.9cm,width=\linewidth,keepaspectratio]{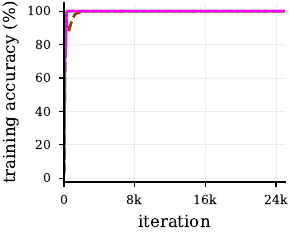}\end{minipage}\hfill
	\begin{minipage}[t]{0.32\linewidth}\centering{\scriptsize MNIST (Omnigrok)}\\[2pt]\includegraphics[height=2.9cm,width=\linewidth,keepaspectratio]{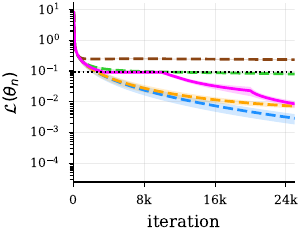}\\\includegraphics[height=2.9cm,width=\linewidth,keepaspectratio]{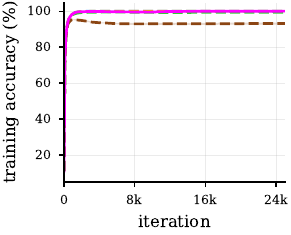}\end{minipage}\\
	\includegraphics[scale=0.8]{G_quadratic_legend}
	\caption{Training loss (top) and training accuracy (bottom) for the runs of Figure~\ref{fig:grokking}. The dotted line is $\cL^\star+\eta$.}
	\label{fig:grokking-train}
\end{figure}

\end{document}